\documentclass{article}
\usepackage[T1]{fontenc}
\usepackage{microtype}
\usepackage{graphicx}
\usepackage{booktabs}
\usepackage{hyperref}

\usepackage[preprint]{icml2027}
\makeatletter
\renewcommand{\ICML@preprint}{\textit{Preprint.}}
\makeatother
\hypersetup{pdftitle={REVEAL: Vision-Language Models Encode More Graph Information Than Their Answers Suggest},
  pdfauthor={Yosef Yehoshua, Moshe Eliasof}, pdfsubject={}, pdfkeywords={vision-language models, graph learning, linear probing, graph neural networks}}
\usepackage{amsmath,amssymb,amsfonts}
\usepackage{amsthm}
\usepackage{bm}
\usepackage[capitalise,noabbrev]{cleveref}
\usepackage{xcolor}

\newtheorem{proposition}{Proposition}

\newcommand{\ours}{\textsc{Reveal}}
\newcommand{\oursbf}{REVEAL}
\newcommand{\Ahat}{\hat{\mathbf{A}}}
\newcommand{\Cen}{\mathrm{center}}
\newcommand{\R}{\mathbf{R}}
\newcommand{\Kmat}{\mathbf{K}}
\newcommand{\Cmat}{\mathbf{C}}
\newcommand{\X}{\mathbf{X}}

\begin{document}

\icmltitlerunning{REVEAL: VLMs Encode More Graph Information Than Their Answers Suggest}

\twocolumn[
\icmltitle{REVEAL: Vision--Language Models Encode More Graph Information\\ Than Their Answers Suggest}

\begin{icmlauthorlist}
\icmlauthor{Yosef Yehoshua}{runi}
\icmlauthor{Moshe Eliasof}{bgu}
\end{icmlauthorlist}

\icmlaffiliation{runi}{Reichman University, Herzliya, Israel}
\icmlaffiliation{bgu}{Ben-Gurion University of the Negev, Beer-Sheva, Israel}

\icmlcorrespondingauthor{Moshe Eliasof}{eliasof@bgu.ac.il}

\icmlkeywords{vision-language models, graph learning, linear probing, graph neural networks}

\vskip 0.3in
]

\printAffiliationsAndNotice{}

\begin{abstract}
A wrong answer from a vision--language model about a graph image does not tell whether the information was missing from the image, not extracted by the model, or extracted but left out of the answer. To separate these cases, we render graphs as covariance maps, whose content we characterize mathematically, and measure on the same images what can be read from the pixels, from the features of the model, and from its answers. On synthetic graphs, simple image statistics recover this information, and a linear probe recovers it from the features of every model to which we apply it. However, models of different families and sizes largely leave it out of their answers, and several of them give the same answer to almost every image, which no renaming of the answers can correct. To study this discrepancy between the features and the answers, we patch the image features of one model and find that they drive its answers, but toward labels that are often wrong. We therefore propose REVEAL, a linear readout on the features that recovers the information from a few labels, in most of our settings more accurately than the same labeled images given to the model in context. Fine-tuned with the model, REVEAL matches graph neural networks tuned on the same graphs on two long-range benchmarks. These results indicate that vision--language models encode more graph information than their answers suggest, and that a linear readout makes it usable for graph learning.
\end{abstract}

\section{Introduction}
\label{sec:intro}
A growing body of work gives vision--language models (VLMs) graphs drawn as images, mostly node--link drawings, and asks them about the structure of the graph \citep{gita2024,visiongraph2024,zhu2025vgcure,graphverse2026fu}. However, a fluent description
of the image does not mean that the model has recovered the structure of the graph. Information about this
structure can be lost at three stages: it may be missing from the image, it may be present in the image but not reach
the internal representation, or it may reach the representation and still be absent from the answer. Each stage calls
for a different remedy: a better image, a better encoder, or a better way of reading out what the representation holds.

Recent works show that current VLMs report less than their inputs contain. Specifically, they fail on
perception tasks that specialist models solve \citep{fu2024blink}, miss simple geometric details \citep{blindtest2024},
and perform worse than a direct readout of their own vision encoders \citep{hiddenplainsight2025}. For node--link
diagrams, edge information is not linearly available in the vision encoder and appears only in the language model
\citep{yoshida2026nodes}, and works that feed graphs to VLMs as drawings measure only the accuracy of the answer,
as Section~\ref{sec:related} reviews. Because the content of natural images and free-form drawings is not
characterized, a wrong answer on them does not tell at which stage the information was lost. We therefore ask:

\begin{center}
\fbox{\parbox{0.93\columnwidth}{\itshape When a graph is drawn as an image, which structural quantities does the image
carry, which of them can a pretrained vision--language model access, and what does it take for the model to report them?}}
\end{center}

\begin{figure}[t]
\centering
\includegraphics[width=\columnwidth]{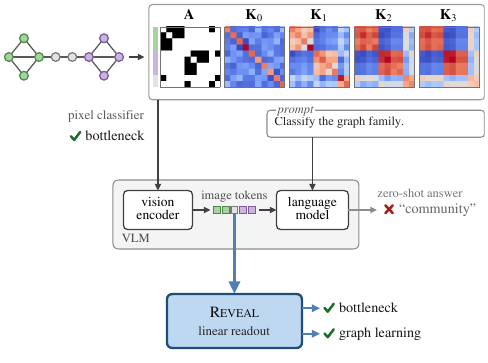}
\caption{Our three measurements on a bottleneck graph: a pixel classifier on the image and a linear readout of the image-token features, both trained on labeled images, name the family, while the zero-shot answer of the VLM names another. These outputs measure whether the structure of the graph is carried by the image, accessible in the features, and reported in the answer. \ours{}, the linear readout, also makes the image an input for graph learning. The colors of the image tokens mark, schematically, the node groups that the tokens keep.}
\label{fig:teaser}
\end{figure}

\textbf{Our approach.} We render a graph as an image whose graph-dependent content can be characterized analytically: its
adjacency matrix beside the node--node covariance maps of \citet{eliasof2026allin} at increasing propagation depths,
as Section~\ref{sec:render} describes. On these images, a pixel
classifier trained on labeled images measures what is carried, a linear probe trained on the frozen features of the
model measures what is linearly decodable from them, which we call accessible, and the zero-shot answer measures what
is reported. We show that, in expectation, the
covariance panels are blind to the sign of the propagation operator and, for one-hot
features, carry only its even powers, which a family of cross-depth maps completes, and that image resolution bounds
which node-level quantities survive. Figure~\ref{fig:teaser} illustrates the three measurements: in our experiments, supervised classifiers of the image and
of the features of the model recover the graph family almost perfectly, while the zero-shot answers often name another family. For example, under one prompt, Qwen3-VL-8B answers ``community'' for $67$ of $70$ images of seven graph families. No renaming of its answers can therefore be right on more than $13$ of these images, whereas a linear probe on its image features classifies $68$ of them correctly. On these synthetic families, global statistics of the image and a randomly initialized vision encoder also recover the labels, which confirms that the image carries them. Our diagnosis therefore asks whether this information remains accessible in the features of the VLM and is expressed in its answers. To read out what the answers omit, we propose \ours{}, a supervised linear readout on these
features. With the same labeled images, \ours{} improves on in-context examples in most of the settings that we compare, and, fine-tuned with the model, it makes the image an input for graph learning. Our main contribution is a diagnostic study of graph-derived images, which measures, on the same tasks, what is recovered from the rendered pixels, from the frozen features of the VLM, and from its answers.

Our contributions are as follows:
\begin{itemize}
\item We formulate a three-stage measurement of what a VLM does with a graph drawn as an image (carried, accessible,
reported), with a concrete test for each stage that does not rely on interpreting model internals.
\item We present a theoretical analysis of the covariance-map rendering: which operator powers its covariance
panels carry in expectation, how the family of cross-depth maps completes them, and how resolution limits node-level content.
\item We show that the graph-derived labels that the image carries remain linearly decodable from the image representations
of the six models we probe, while the zero-shot answers of thirteen VLMs and of two model families at sizes up to 397
billion parameters largely omit them on synthetic graphs, and several models give the same answer to almost every image, which no renaming of the answers can correct.
\item With activation patching on one model, we show that its image-token states drive its answers toward its own,
often incorrect, labels, and across sixteen fine-tuned models, we show that adapting the vision encoder alone nearly
matches adapting all modules on synthetic tasks.
\item We propose \ours{} (\textsc{Re}adout of \textsc{V}ision--language \textsc{E}mbeddings for gr\textsc{a}ph
\textsc{L}earning) and show that it recovers this information from a few labels, more accurately than the same labeled images given in context in $90$ of our $96$ comparisons, and, fine-tuned with the model, makes the image an
input for graph learning on two long-range targets, where it reaches a lower mean error than graph neural networks (GNNs) tuned on
the same graphs and improves on the statistics of the rendering almost threefold on ECHO-energy.
\end{itemize}

\section{Related Work}
\label{sec:related}
\textbf{Graphs for vision--language models.} Several works give graphs to multimodal models as node--link drawings
\citep{gita2024,visiongraph2024}, train models to recognize rendered graph features \citep{deng2024graphvis}, or
serialize graphs as text \citep{talklikeagraph2023,gpt4graph2023}. Recent benchmarks evaluate visual graph reasoning
at scale \citep{graphverse2026fu}. These works evaluate what the models answer, while in this work, we
separate a missing signal from an unreported one by using a matrix rendering whose content is known in closed form.
\citet{zhu2025vgcure} benchmark fourteen VLMs on fundamental visual graph understanding and improve them by fine-tuning, and \citet{zhao2025underappreciated} fine-tune pretrained vision models with prediction heads on rendered graphs and compare them with GNNs on global structural properties. Distinctively, we measure on the same images what the image carries, what the model represents, and what it reports.

\textbf{Seeing and saying in vision--language models.} Prior work shows that multimodal models fail on
perception tasks \citep{fu2024blink,blindtest2024} and underuse information present in their own visual features
\citep{hiddenplainsight2025}, also on data visualizations \citep{bottlenecks2025}, and probing studies locate where diagram information becomes available
\citep{yoshida2026nodes}\ and how language models organize a prompt across depth \citep{eliasof2026how}. These works establish this gap on natural images, diagrams and data visualizations. In contrast, we
use graph renderings whose expected content we characterize in closed form, measure the gap also on property targets, and quantify
the supervision and the parameters needed to close it.

\textbf{Expressivity of graph representations.} Message-passing networks are bounded by the one-dimensional
Weisfeiler--Leman (1-WL) test \citep{xu2019gin,morris2019wl}, do not count connected substructures of three or more nodes as induced subgraphs \citep{chen2020count},
and can underperform on long-range tasks \citep{dwivedi2022lrgb,echo2025}. Spectral invariants, such as the eigenvalues of the
adjacency matrix, can separate graphs that 1-WL does not, including the circulant skip-link graphs of
\citet{murphy2019relational}. Section~\ref{sec:spectral} characterizes the expected covariance panels in these terms. An
extended discussion is in Appendix~\ref{app:related}.

\section{Information Preserved by the Covariance Rendering}
\label{sec:carry}
To separate the three stages, we need an image whose graph-dependent content can be characterized. We therefore
render the covariance maps of \citet{eliasof2026allin} as an image, characterize what it carries and what rasterization
removes, and define our readout \ours{} and three measurements on one image. Section~\ref{sec:access} uses Proposition~\ref{prop:even} to rule out the sign of the operator as a cause of
the reporting gap, and we test Proposition~\ref{prop:bank} on CSL, as Section~\ref{sec:spectral} shows, and with kernel ridge regression on the four benchmarks of Section~\ref{sec:compute}, where the cross-depth maps lower the error, as \Cref{app:simple} shows.

\subsection{The covariance-map rendering}
\label{sec:render}
\begin{figure*}[t]
\centering
\includegraphics[width=\textwidth]{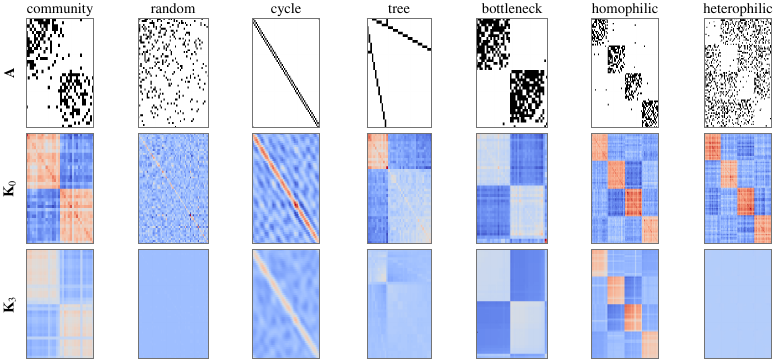}
\caption{One rendered graph per family, with the adjacency panel $\mathbf A$ and the covariance panels $\Kmat_0$ and $\Kmat_3$ of the images that the models receive, as \Cref{sec:render} describes. Each family leaves its own pattern, such as blocks for communities and bottlenecks and a band for cycles. We draw the covariance panels in blue--red, and the models receive the same values in viridis.}
\label{fig:families}
\end{figure*}

The rendering takes a graph $G=(V,E)$ with $n=|V|$ nodes, adjacency $\mathbf{A}\in\{0,1\}^{n\times n}$ and node
features $\X\in\mathbb{R}^{n\times d}$. We write $\Ahat=\tilde{\mathbf D}^{-1/2}(\mathbf A+\mathbf I)\tilde{\mathbf D}^{-1/2}$ for
the symmetric normalized propagation operator with self-loops, where $\tilde{\mathbf D}$ is the degree matrix of
$\mathbf A+\mathbf I$, and $\Cen(\cdot)$ for centering each column. Because datasets differ
in their feature dimension $d$, the rendering maps the features to a fixed width $h$ with a random projection
$\mathbf{W}\in\mathbb{R}^{d\times h}$ of independent $\mathcal N(0,1)$ entries, and then propagates them along the graph for $P$ steps,
\begin{equation}
\R_0=\tfrac{1}{\sqrt h}\,\X\mathbf{W},\qquad \R_p=\Ahat\,\R_{p-1},\quad p=1,\dots,P,
\label{eq:prop}
\end{equation}
so that $\R_p\in\mathbb{R}^{n\times h}$ holds the features after $p$ propagation steps. At every depth, the rendering
records how similar each pair of nodes is, through the centered node--node Gram matrix, the
\emph{covariance map} at depth $p$,
\begin{equation}
\Kmat_p=\Cen(\R_p)\,\Cen(\R_p)^\top\in\mathbb{R}^{n\times n},
\label{eq:covariancemap}
\end{equation}
and tiles $\mathbf A\,|\,\Kmat_0\,|\cdots|\,\Kmat_P$ into one image with $P=3$. The implementation stores $h^{-1}\Kmat_p$,
a constant factor that leaves the colors of every panel unchanged, because each image fits its color scale to its panels. This factor comes in addition to the factor $h^{-1}$ that $\R_0$ already contributes to $\Kmat_p$. The seven-way images carry fixed panel
titles and color bars, but no family name, node count or seed. Figure~\ref{fig:families} shows
the rendering of one graph per synthetic family. We note that $\Kmat_p$ is permutation equivariant: a permutation
$\bm\Pi$ of the nodes, applied to the graph and to the rows of $\X$ with $\mathbf W$ fixed, maps $\Kmat_p$ to $\bm\Pi\Kmat_p\bm\Pi^\top$. Its spectrum therefore does not depend on node order,
although the pixels do.

\textbf{Computational complexity.} The maps $\Kmat_0,\dots,\Kmat_P$ cost $O(ndh+Pn^2h)$ time and the cross-depth maps of
Section~\ref{sec:spectral} cost $O(ndh+P^2n^2h)$, quadratic in $n$ like any $n\times n$ image, as Appendix~\ref{app:cost} shows.

\textbf{Resolution.} A panel with $\rho$ rendered rows pools several nodes into one row once $n>\rho$, and Proposition~\ref{prop:reslocal} in Appendix~\ref{app:resolution} shows that pooled nodes then share their estimate of any node-level quantity. Our panels have about $360$ rows, and at least $98\%$ of the graphs in every split of the benchmarks of \Cref{tab:native} have at most $360$ nodes.

\textbf{Synthetic graph families.} The synthetic families are
\emph{community} (a stochastic block model), \emph{random} (Erd\H{o}s--R\'enyi), \emph{cycle}, \emph{tree},
\emph{bottleneck} (two near-cliques joined by a short path), and the \emph{homophilic} and \emph{heterophilic} block
models of Appendix~\ref{app:setup}, whose edges run mostly within or mostly between blocks. The block families carry noisy block-indicator
node features, least noisy for homophilic graphs. Their nodes are ordered by generator block and then by degree, and the
blocks therefore appear contiguous. Section~\ref{sec:report} tests random orders. We call homophilic
and heterophilic graphs the \emph{relational} families, because they are defined by how their edges relate to the
node features. In the seven-way task, the label of a graph is its generator, although several of these names
overlap in meaning and a bottleneck graph contains two communities. We therefore also test topological property targets in Section~\ref{sec:report}.

\subsection{Operator powers in the expected maps}
\label{sec:spectral}
We first ask which functions of the graph the maps of Equation~\eqref{eq:covariancemap} can contain, independently of any model that receives the image.
Because $\R_p=\Ahat^{p}\R_0$, both factors of $\Kmat_p$ pass through $\Ahat^{p}$.

\begin{proposition}[Even-power reach]
\label{prop:even}
Let $\mathbf J=\mathbf I-\tfrac1n\mathbf 1\mathbf 1^\top$ be the centering matrix, so that $\Cen(\mathbf M)=\mathbf J\mathbf M$.
In expectation over the random projection $\mathbf{W}$,
\begin{equation}
\mathbb{E}[\Kmat_p]=\mathbf J\,\Ahat^{p}\,\X\X^\top\Ahat^{p}\,\mathbf J.
\label{eq:even}
\end{equation}
For one-hot features ($\X=\mathbf I$), $\mathbb{E}[\Kmat_p]=\mathbf J\Ahat^{2p}\mathbf J$, so the expected maps $\{\mathbb{E}[\Kmat_p]\}_{p=0}^{P}$
reach only the even powers $\Ahat^{0},\Ahat^{2},\dots,\Ahat^{2P}$ of the operator, seen through the centering. On
regular graphs $\mathbf J$ commutes with $\Ahat$, and $\mathbb{E}[\Kmat_p]=\Ahat^{p}\bm\Sigma\Ahat^{p}$ with
$\bm\Sigma=\mathbf J\X\X^\top\mathbf J$.
\end{proposition}

\noindent The proof in Appendix~\ref{app:proofs} follows from $\mathbb{E}[\mathbf W\mathbf W^\top]=h\mathbf I$. Because both
factors of a map pass through the same power of $\Ahat$, each map is unchanged when $\Ahat$ is replaced by $-\Ahat$, for any
features and every projection, not only in expectation. For one-hot features, the expected maps are also blind to the sign of each
eigenvalue of $\Ahat$ and hence carry no odd-power structure, although the adjacency panel still shows $\mathbf A$ itself. We call $\Kmat_p$ the \emph{standard maps}.

\textbf{Cross-depth maps restore the odd powers.} This loss of information comes from multiplying each depth by itself, not from
the projection. Keeping the projection and pairing two different depths gives the cross-depth map
\begin{equation}
\begin{aligned}
\Cmat_{p,q}&=\Cen(\R_p)\,\Cen(\R_q)^\top,\\
\mathbb{E}[\Cmat_{p,q}]&=\mathbf J\Ahat^{p}\X\X^\top\Ahat^{q}\mathbf J,
\end{aligned}
\label{eq:cross}
\end{equation}
which is again an $n\times n$ panel and, for one-hot features, equals $\mathbf J\Ahat^{p+q}\mathbf J$ in expectation.
Because $p+q$ can now be odd, $\Cmat_{0,1}$ and $\Cmat_{1,2}$ reach $\Ahat^{1}$ and $\Ahat^{3}$,
as Figure~\ref{fig:method} in Appendix~\ref{app:crossdepth} illustrates. Our cross-depth rendering appends only $\Cmat_{0,1}$ and $\Cmat_{1,2}$, which add the degrees $1$ and $3$, so the rendering reaches the degrees
$0$ to $4$ and $6$, whereas the proposition concerns the whole family.
\begin{proposition}[Degree-$2P$ completeness of the cross-depth maps]
\label{prop:bank}
In expectation over the projection, $\mathbb{E}[\Cmat_{p,q}]=\mathbf J\Ahat^{p}\X\X^\top\Ahat^{q}\mathbf J$ for all
$0\le p,q\le P$. For one-hot features, the symmetrized expected maps span $\{\mathbf J\,\phi(\Ahat)\,\mathbf J\}$ over
all polynomials $\phi$ of degree at most $2P$, whereas the expected standard maps $\mathbb{E}[\Kmat_p]$ span only
those with even $\phi$.
\end{proposition}

\noindent The proof in Appendix~\ref{app:proofs} applies the identity of Proposition~\ref{prop:even} to every pair $(p,q)$. The span is the family of degree-$2P$ polynomial filters, of which
the standard maps reach only the even half. Appendix~\ref{app:proofs} also relates the maps to message passing: on regular
graphs with one-hot features, spectral classifiers of the expected standard maps separate at least what 1-WL separates,
and those of the expected cross-depth maps separate the same graphs as the adjacency spectrum.

\textbf{What the rendered maps retain.} On the ten classes of circulant skip-link graphs (CSL) of
\citet{murphy2019relational}, regular graphs that 1-WL does not distinguish, the expected standard maps already separate
every class, as we prove in Appendix~\ref{app:proofs}. With $24$ averaged projections, a linear classifier of the
spectra reaches $0.92$ with all six cross-depth maps and $0.61$ with the standard maps, as Table~\ref{tab:csl} in
Appendix~\ref{app:crossdepth} shows. On the main tasks, with the rendered node features, single-projection spectra separate the families and
the property levels as well as the expected maps, as Appendix~\ref{app:crossdepth} shows. We therefore measure what each
image carries with the pixel classifier of Section~\ref{sec:measures}.

\subsection{Three measurements on one image}
\label{sec:measures}
With the content of the image fixed, we measure three quantities, each without interpreting the
internals of the model. \textbf{Carried} is what a classifier trained on the rendered pixels recovers, the \emph{pixel
classifier}: a logistic regression on frozen ImageNet features \citep{resnet2016} or a convolutional network. It bounds
from below what the image contains for a trained model. \textbf{Accessible} is what a linear
\emph{probe} recovers from the frozen features of the VLM itself, at its input embeddings and at its
layers. It measures linear accessibility, not use. \textbf{Reported} is what the model answers when asked, zero-shot,
with a fixed prompt. The three measurements use the same kind of rendered image and differ in supervision: the first
two are trained on labeled images, the third receives none. Comparing them therefore separates access regimes: a
large gap shows that a label is decodable with supervision but not reported without it, not that the model knows the
answer and withholds it.
We call the difference between what is accessible and what is reported the \emph{reporting gap}. To close it, we
propose \ours{}, a \emph{readout} that shares the form of the probe, a linear head on the features of the VLM, but is used
as a predictor rather than as a measurement. We train it on labeled images with the model frozen or adapted
in Section~\ref{sec:close} and, with adapters on all modules, on graph benchmarks in Section~\ref{sec:compute}.

\section{Experiments}
\label{sec:setup}
We organize the experiments around four questions, the first two on the stages of Section~\ref{sec:measures} and the last two
on what closes the reporting gap and what \ours{} then computes:
\begin{itemize}
\item[(Q1)] Are the graph-derived labels that the image carries linearly decodable from the features of a pretrained VLM?
\item[(Q2)] Does the model report these labels when asked zero-shot, and do scale, prompting or the rendering change this?
\item[(Q3)] How much supervision does a readout need to recover them from the model, how does it compare with the same labels given in context, and which parameters need to change?
\item[(Q4)] What can \ours{}, fine-tuned on these images, then compute, compared with graph-native models?
\end{itemize}

\textbf{Tasks and models.} The synthetic tasks are the seven-way generator task of Section~\ref{sec:render}, with
$10$ queries per family, where random guessing scores $0.143$, and three-way property questions with ordered levels, where it scores $0.33$, with
$120$ queries each. The property questions ask for the visually salient edge density and for two topological targets, the
bottleneck width and the number of communities. The zero-shot study covers thirteen VLMs from compact open models to
frontier systems, the Qwen3.5 family at sizes from 0.8B to 397B parameters and the Gemma-4 family at sizes from
2B to 31B, and Qwen3-VL-8B. Probes and fine-tuning use open models whose
features we can read: six models for probes, which Appendix~\ref{app:setup} lists, four models for the comparison with in-context examples, sixteen models from six families for fine-tuning,
and Qwen3-VL-8B for the graph benchmarks of Q4.

\textbf{Alternative explanations and baselines.} The pixel classifier rules out that the image lacks the information,
label-shuffled probes rule out that a probe fits noise, and a randomly initialized vision encoder and global image
statistics test whether accessibility needs pretrained features or spatial structure. Raw pixels test whether few-shot
recovery needs the model, and patching tests whether the image-token states drive the answer. A fixed GNN panel of GCN,
GAT, GatedGCN and GPS, five architectures that we tune on validation on the ECHO tasks, and simple learners on the
statistics of the maps give the levels reached on the graph itself and without any VLM.

\textbf{Protocol.} Zero-shot answers use one of two prompts: a \emph{structured prompt}, which asks for
panel-by-panel observations and describes each family in one line, for the eight models of the top block of
Table~\ref{tab:zeroshot}, and a \emph{short prompt}, which names the panels and the labels, for the frontier models
and the two model families of Appendix~\ref{app:scaling}, which answer an independent draw of graphs from the same generators. We report accuracy with Wilson 95\% intervals for the seven-way zero-shot task, and the native metric of each
benchmark for Q4. Unparsed answers count as wrong. We report \ours{} at the end of a fixed schedule (eight or ten epochs). Full protocols are in Appendix~\ref{app:setup}.

\subsection{Linear probes on VLM features (Q1)}
\label{sec:access}
We show that the graph-derived labels the images carry remain linearly decodable from the image-token features of the
open models we probe, for five of them on the images they answer. The images carry the generator family: both pixel classifiers classify all $126$ held-out
images correctly, as does a GCN on the raw graphs, and linear classifiers of global image
statistics without spatial structure, such as the value histogram or moments of the whole image, reach $0.94$ to $1.00$,
as Appendices~\ref{app:robust} and~\ref{app:imgstats} show. The probe on the features of
Qwen3-VL-8B, trained on separately rendered graphs, classifies $67$ or $68$ of the $70$ query
images of Section~\ref{sec:report} correctly at every probed layer, up to the last, and under a random node order,
while probes trained on shuffled labels reach $0.13$ to $0.18$. With the structured prompt, the model itself answers ``community'' for $67$ of them, as Appendix~\ref{app:setup} details. When a model gives its most frequent answer to $m$ of the $70$ images, any fixed renaming of its answers is right on at most $10+70-m$ of them, because the $m$ identical answers are renamed to one family of $10$ images. For Qwen3-VL-8B, this bound is $13$ of $70$, while its probe classifies $68$. \Cref{tab:probezs} shows the same pattern for Llama-3.2-11B and Nemotron-Nano-12B-VL, whose probes are right on all $20$ relational images, while their answers are right on $1$ and $0$ of them, as Appendix~\ref{app:probetab2} shows. On the same $70$ images, the pixel classifier reaches $0.94$ to $0.97$, as \Cref{tab:paired} shows.

\begin{table}[t]
\centering
\caption{Accuracy on the $70$ seven-way query images of a linear probe on the last-layer image-token features and of the zero-shot answers (structured prompt) of the same model, and the highest accuracy that any fixed renaming of the answers can reach, given that the most frequent answer takes $67$, $31$ and $62$ of the $70$ answers. Random guessing scores $0.14$.}
\label{tab:probezs}
\small
\setlength{\tabcolsep}{3.5pt}
\begin{tabular}{lccc}
\toprule
 & & Zero-shot & Renaming \\
Model & Probe $\uparrow$ & answer $\uparrow$ & bound \\
\midrule
Qwen3-VL-8B & 0.97 & 0.14 & 0.19 \\
Llama-3.2-11B & 1.00 & 0.19 & 0.70 \\
Nemotron-Nano-12B-VL & 0.97 & 0.17 & 0.26 \\
\bottomrule
\end{tabular}
\end{table}

\textbf{Adjacency and covariance panels separately.} In Appendix~\ref{app:panels}, the adjacency panel alone and the covariance panels alone each
carry the family for the pixel classifier and for the probe, and the reporting gap therefore does not come from the sign of the
operator, to which Proposition~\ref{prop:even} shows the expected covariance panels are blind.

\textbf{Random vision encoder and permuted pixels.} Decodability does not require pretrained visual features: the probe on Qwen3-VL-8B
reaches $0.94$ to $0.97$ with a randomly initialized vision encoder, and global image statistics read the same labels about as well as the probes do, as Appendices~\ref{app:probectrl} and~\ref{app:imgstats} show. The probe still uses more than these
statistics: a separate permutation of the pixels of each image, which keeps its value histogram, lowers its accuracy to
$0.54$ to $0.79$. The label information therefore reaches the representation, in part through the spatial arrangement
of the image. The reporting gap of Section~\ref{sec:report}
holds whichever form the probe reads, because the answers omit what a simple statistic of the image exposes. The information is therefore neither missing from the
image nor kept from the representations of the probed models.

\subsection{Zero-shot answers of VLMs (Q2)}
\label{sec:report}
We show that the zero-shot answers do not report the decodable labels, and that neither scale, prompting nor a
change of the matrix rendering closes the reporting gap on the relational families. On the seven-way task, the thirteen models of Table~\ref{tab:zeroshot} score between $0.13$ and $0.64$. On the query images of the two blocks, the pixel classifier of Appendix~\ref{app:paired}, trained without any of the query graphs,
scores $0.94$ to $0.99$. The
errors concentrate on the relational families: ten of the thirteen models answer none of the twenty homophilic and
heterophilic queries correctly, and the best, Kimi-K3, answers seven, while the pixel classifier answers all twenty in
both blocks. As Appendix~\ref{app:confusion} shows, two thirds of the analyzed wrong answers are ``community'', including for trees, cycles and random
graphs. Along the
Qwen3.5 and Gemma-4 families of Appendix~\ref{app:scaling}, accuracy on the coarse families tends to improve with size, while the relational families stay at most $8$ of
$20$ up to 397B.

\begin{table}[t]
\centering
\caption{Zero-shot accuracy on the seven-way task ($N=70$, random guessing $0.143$) with Wilson $95\%$ intervals, and correct answers on the $20$ relational queries. The two blocks use different prompts and graphs. $^\dagger$$N=68$, of which $48$ answers use the images and prompt of the first block, as \Cref{app:setup} details.}
\label{tab:zeroshot}
\small
\setlength{\tabcolsep}{3.8pt}
\begin{tabular}{lcc}
\toprule
Model & Accuracy $\uparrow$ & Relational $\uparrow$ \\
\midrule
\multicolumn{3}{l}{\emph{Structured prompt, first draw of graphs}} \\
Llama-3.2-90B & 0.13 [0.07, 0.23] & 0/20 \\
Nemotron-Nano-VL-8B & 0.14 [0.08, 0.24] & 0/20 \\
Nemotron-Nano-12B-VL & 0.17 [0.10, 0.28] & 0/20 \\
Llama-3.2-11B & 0.19 [0.11, 0.29] & 1/20 \\
Nemotron-omni-30B & 0.20 [0.12, 0.31] & 1/20 \\
GPT-4o-mini & 0.33 [0.23, 0.44] & 0/20 \\
Mistral-Medium & 0.34 [0.24, 0.46] & 0/20 \\
Llama-4-Maverick & 0.64 [0.53, 0.74] & 0/20 \\
\midrule
\multicolumn{3}{l}{\emph{Short prompt, second draw of graphs}} \\
GPT-4o$^\dagger$ & 0.44 [0.33, 0.56] & 0/20 \\
GPT-4.1$^\dagger$ & 0.44 [0.33, 0.56] & 0/20 \\
Kimi-K3 & 0.46 [0.35, 0.57] & 7/20 \\
Gemma-4-31B & 0.50 [0.39, 0.61] & 0/20 \\
GPT-5.5 & 0.56 [0.44, 0.67] & 0/20 \\
\bottomrule
\end{tabular}
\end{table}

\textbf{Property questions.} The gap holds on the three-way property questions of Table~\ref{tab:prop} in Appendix~\ref{app:prop}, whose
labels do not depend on a naming convention: the larger models read edge density, visible as the fill of the heatmaps, reasonably well, while on
bottleneck width and the number of communities the seven Qwen3.5 and Gemma-4 models of Table~\ref{tab:prop} score between $0.14$ and $0.38$, compared with $0.33$ for random guessing.
On the $36$ test images of the pixel classifier, probes on the features of Qwen3.5-9B and Gemma-4-E4B read all three targets at
$0.67$ to $1.00$ at every probed layer, at most $0.06$ below the pixel classifier, as Table~\ref{tab:propprobe} shows. In our
generators both topological targets co-vary with the edge count, which the adjacency panel shows as its darkness and from which
a linear classifier recovers them, as Appendix~\ref{app:imgstats} shows. With the number of edges fixed and the nodes in the block order that the community prompt describes, this classifier decreases to the level of random guessing, while the pixel classifier still reads community count at $0.83$ and bottleneck width at $0.75$, and texture descriptors read community count at $1.00$, as Appendix~\ref{app:propmatched} shows. On these images, the probes of Qwen3.5-9B and Gemma-4-E4B read both targets at $0.58$ to $0.97$ at every probed layer, while the answers of the same models are right on $0.25$ to $0.44$. Gemma-4-31B answers community count at $0.89$ once the blocks are contiguous, and bottleneck width at $0.33$. In a random node order, the pretrained features of Qwen3-VL-8B read both targets better than a randomly initialized vision encoder at each of five layers.

\textbf{Label names, prompts and decoding.} The answer follows the vocabulary of the prompt. With the model and the $70$ images fixed,
Nemotron-Nano-12B-VL answers ``community'' most often with the family names ($62/70$) and ``cycle'' with the labels
Type~A--G ($70/70$), and every prompt or in-context intervention in Appendix~\ref{app:prompts}
keeps it within $0.03$ of random guessing. Likewise, Qwen3-VL-8B moves from $0.14$ to $0.37$ between the two prompts, as Appendix~\ref{app:setup} shows, and
Appendix~\ref{app:decoding} shows that decoding noise explains neither result. No renaming of the answers closes the gap: Gemma-4-31B, for example, answers ``community'' for $45$ of the $70$ images, and its accuracy of $0.50$ already equals the bound of Section~\ref{sec:access} for any renaming, as Appendix~\ref{app:confusion} shows.

\textbf{Activation patching.} When we replace the image-token states of one query image with those of another
at the input of decoder block $9$, Qwen3-VL-8B gives the answer for the other image in $0.74$ of the pairs, also when that answer is not its usual one,
compared with $0.17$ when the same states are replaced by noise of matched norm, as Table~\ref{tab:patch} in Appendix~\ref{app:steer} shows. Where
that answer is wrong, the patched answer follows it in $0.62$ of the pairs and gives the family of that image
in $0.17$. These states therefore causally influence the generated label, which follows the prediction for the source
image rather than its family. Because the intervention replaces all image-token states, it tests the image
representation as a whole.

\textbf{Node order and node--link drawings.} Under three random node orders of the query graphs,
the pixel classifier stays at $0.94$ to $0.97$, while Qwen3-VL-8B answers
``community'' for all $70$ images under every order, as Appendix~\ref{app:setup} details. With neutral labels, maximum reasoning effort raises the accuracy of GPT-5.5 from $0.20$ to $0.50$ and a node--link drawing
to $0.76$, which stays below the $0.94$ to $0.99$ of the pixel classifier, as Appendix~\ref{app:effort} shows.

\subsection{Few-shot readout, in-context examples and fine-tuning (Q3)}
\label{sec:close}
If the labels are decodable but not reported, a few labels should suffice to read them out, and we
show that it does. On the frozen features of SmolVLM2, \ours{}, trained with one labeled example per family, raises seven-way
accuracy from the level of random guessing, which is also the zero-shot accuracy, to $0.90$ on average over fifty random choices of the
examples, as Appendix~\ref{app:setup} details. The rendering is nearly linearly separable by itself: the same linear classifier on the raw
pixels reaches $0.84$ with one example and matches the features from two examples on, whereas a randomly initialized
vision encoder lowers the one-example accuracy to about $0.70$, and the pretrained features are ahead of it on every one of the fifty draws with one and with two examples per family, as Appendix~\ref{app:probectrl} shows. Pretraining therefore makes
the readout more sample efficient.

\textbf{In-context examples with the same labels.} Because a readout uses labeled images that a zero-shot answer does not receive, we also give the same labeled images to the model in its prompt. As \Cref{tab:iclmain} shows for one labeled image per class, \ours{} on the frozen middle layer improves on the in-context answers of the same model in $14$ of the $16$ settings, and over one to all labeled images per class in $90$ of $96$ comparisons, as \Cref{app:icl} details. On the seven-way task, \ours{} reaches $0.82$ to $0.90$ from one image per family, and on Qwen3-VL-8B its $0.87$ exceeds the $0.84$ that the model answers with all $30$ images per family in its prompt, $104{,}044$ prompt tokens per query. On bottleneck width, in-context examples raise Gemma-4-31B to $0.81$ from one image per level, and \ours{} reaches $0.81$ from sixteen images per level on. The comparison therefore depends on the model and the task.

\begin{table}[t]
\centering
\caption{Our comparison of \ours{} on the frozen middle layer and in-context examples with the same labeled image per class (\ours{}/in context, mean over three draws). The higher value of each pair is in \textbf{bold}. Random guessing scores $0.14$ on the seven-way task and $0.33$ on the property tasks.}
\label{tab:iclmain}
\footnotesize
\setlength{\tabcolsep}{2.6pt}
\begin{tabular}{lcccc}
\toprule
Model & Seven-way & Density & Width & Community \\
\midrule
Qwen3-VL-8B & \textbf{0.87}/0.55 & \textbf{0.61}/0.31 & \textbf{0.53}/0.50 & \textbf{0.53}/0.31 \\
Gemma-4-E4B & \textbf{0.82}/0.34 & \textbf{0.76}/0.56 & \textbf{0.58}/0.36 & \textbf{0.48}/0.31 \\
Qwen3.5-9B & \textbf{0.90}/0.44 & \textbf{0.68}/0.65 & \textbf{0.56}/0.48 & \textbf{0.59}/0.29 \\
Gemma-4-31B & \textbf{0.90}/0.85 & 0.74/\textbf{0.77} & 0.51/\textbf{0.81} & \textbf{0.64}/0.56 \\
\bottomrule
\end{tabular}
\end{table}

\textbf{Fine-tuning by module.} Adapting the vision encoder matches adapting all modules. We fine-tune SmolVLM2-2.2B with the readout on five
synthetic property tasks and vary the trained parameters: vision-encoder adapters reach $0.89$, as much as all-module
adapters, and keep $0.79$ on recolored renderings, as \Cref{tab:lora} in Appendix~\ref{app:crossmodel} shows. Across sixteen models from six families, vision-encoder adapters raise the mean accuracy of a head alone from $0.66$ to $0.85$,
close to the $0.87$ of all-module adapters. 
\subsection{\oursbf{} on graph benchmarks (Q4)}
\label{sec:compute}
We train
\ours{} with Qwen3-VL-8B and adapters on all modules on renderings of four long-range benchmarks, ECHO-energy and
ECHO-diameter \citep{echo2025} and Peptides-struct and Peptides-func \citep{dwivedi2022lrgb}, and compare it with two GNN
references: the best architecture of a fixed panel on test, an optimistic reference, and GNNs tuned on validation.

\begin{table}[t]
\centering
\caption{Test error on four long-range benchmarks of \ours{}, the best architecture of a fixed GNN panel on test, GNNs tuned on validation by us on ECHO and by \citet{tonshoff2024gapfu} on Peptides, and kernel ridge regression on the statistics of the rendering\ (on ECHO-diameter, the spectra of the adjacency matrices, selected by cross-validation), as \Cref{app:tuned,app:simple} describe. The best mean in each column is in \textbf{bold}.}
\label{tab:native}
\small
\setlength{\tabcolsep}{3.5pt}
\begin{tabular}{lcccc}
\toprule
 & \multicolumn{2}{c}{ECHO} & \multicolumn{2}{c}{Peptides} \\
\cmidrule(lr){2-3}\cmidrule(lr){4-5}
 & energy & diameter & struct & func \\
Method & MAE $\downarrow$ & MAE $\downarrow$ & MAE $\downarrow$ & AP $\uparrow$ \\
\midrule
GNN panel & 0.041 & 0.023 & 0.303 & 0.622 \\
Tuned GNN & 0.0090 & 0.0148 & \textbf{0.246} & \textbf{0.686} \\
Kernel ridge & 0.021 & 0.0164 & 0.274 & 0.583 \\
\midrule
\ours{} (Ours) & \textbf{0.0075} & \textbf{0.0137} & 0.278 & 0.466 \\
\bottomrule
\end{tabular}
\end{table}

\textbf{Comparison with GNNs.} On both ECHO tasks, \ours{} reaches a lower mean error than the GNNs, as Table~\ref{tab:native} shows.
On identical ECHO-energy data, \ours{} reaches $0.0075\pm0.0001$ over three training seeds, below the $0.0090\pm0.0018$ of a GPS \citep{rampasek2022gps} tuned on validation over $116$
configurations of five architectures\ per task, and on ECHO-diameter every seed of \ours{} is below every seed of the tuned GPS, with means of $0.0137$ and $0.0148$ ($p=0.05$), as Appendix~\ref{app:tuned} shows. On the scale of the targets, \ours{} removes $91.0\%$ and $90.9\%$ of the error of predicting the mean of the training targets on ECHO-energy and ECHO-diameter, while the tuned GPS removes $89.2\%$ and $90.1\%$, as Appendix~\ref{app:traincost} details. \ours{} follows
one fixed schedule without validation data and trains about $105$ million parameters, compared with at most $5.3$ million for the GNNs, which are tuned on validation, as Appendix~\ref{app:traincost} details. On Peptides-struct, \ours{} improves on the GNN panel, with $0.278$ compared with $0.303$, and on the multi-label Peptides-func it reaches an average precision of $0.466$. With $300$ to $3{,}000$ training graphs, \ours{} is below every GNN of the panel trained on the same graphs on ECHO-diameter and Peptides-struct, as \Cref{app:peptides} shows, and its frozen features improve on randomly initialized vision features at every layer on the four benchmarks, as \Cref{app:frozenbench} shows.

\textbf{Kernel ridge regression on image statistics.} Without any VLM, kernel ridge regression on statistics of the
rendering reaches almost three times the error of \ours{} on ECHO-energy and a higher error on ECHO-diameter, and it matches
\ours{} on Peptides-struct, as Table~\ref{tab:native} and Appendix~\ref{app:simple} show. On Peptides-func, kernel ridge reaches an average precision of $0.583$ on the map spectra and $0.487$ on the pixels of the rendering. Among four renderings of the same graphs, the covariance map, whose panel $\Kmat_0$ displays the node features, gives \ours{} an accuracy of $0.86$ on ECHO-energy binned into tertiles, compared with $0.42$ to $0.56$ for the others, and is within $0.04$ of the adjacency plot on the other three tasks, as Appendix~\ref{app:render} shows.

\section{Discussion and Conclusion}
\label{sec:conclusion}
In this paper, we studied how much of the structure of a rendered graph a vision--language model holds and how much it
reports. We separate the image, the representation and the answer on covariance-map
renderings, whose expected content we characterize: for one-hot features, the expected standard maps carry only the even
powers of the propagation operator, cross-depth maps complete them, and resolution bounds what survives per node. We show
that the graph structure is linearly decodable from the image representations of every model that we probe, while the
zero-shot answers of thirteen VLMs, of models with up to 397 billion parameters and under several prompts, largely omit it
on synthetic graphs. Several models give the same answer to almost every image, which no renaming of the answers corrects, and the structure is therefore hidden in the model rather than missing from the image. To make it usable, we
present \ours{}, a linear readout that recovers it from a few labels, improves on in-context examples with the same labels in most of our comparisons, and, fine-tuned with the model, reaches a lower mean
error than GNNs tuned on the same graphs on two long-range benchmarks and improves on the statistics of the rendering on
both.

\textbf{Scope and future directions.} Our findings regard the graph renderings, tasks, prompts and models that we evaluate. On our synthetic families, simple image statistics also recover the labels, which confirms that the image carries them. The probes measure what a supervised linear readout recovers from the representation, and the activation patching of \Cref{sec:report} shows that the image representation drives the answer. In-context examples with the same labels improve the answers in some settings, as for Gemma-4-31B on bottleneck width. Extending the same controlled diagnosis to other technical figures and to graphs with more nodes than a panel has rows, and developing more computationally efficient ways to recover and use this information, are natural directions for future work. We report the training cost of each method in \Cref{app:traincost}.
Our findings suggest that, on graphs drawn as images, zero-shot accuracy underestimates the information that reaches
the representations of VLMs. The three measurements locate the loss of information after the representation, where the image states drive the answer and the answer follows the label vocabulary of the prompt, as Section~\ref{sec:report} shows. We
believe that \ours{} opens the way to graph learning with pretrained VLMs, and that aligning what these models report
with what their representations already hold is a natural next step for graphs drawn as images.

\clearpage
\section*{Acknowledgements}
ME acknowledges support from the Israel Science Foundation through a personal grant (ISF 3062/26) and an equipment grant (ISF 3066/26), as well as support from the Israeli Ministry of Innovation, Science \& Technology.

\section*{AI Use Statement}
In this work, we used generative AI tools to improve the clarity and readability of the text. We have reviewed all
AI-assisted work. We take responsibility for the final content of this work, including text, claims, or artifacts
produced with the aid of generative AI.

\bibliographystyle{icml2027}
\bibliography{references}
\clearpage
\appendix
\crefalias{section}{appendix}
\crefalias{subsection}{appendix}
\onecolumn

\section{Extended related work}
\label{app:related}
Table~\ref{tab:positioning} summarizes how the closest lines of work
differ from ours along the axes that matter for the question of this paper: how the graph enters the model, whether
the structure is read globally as a whole-matrix pattern or traced locally, whether the model is asked to report
the structure, whether the image content is known in closed form, and whether the study separates what the input
carries, what the model can access and what it reports.

\textbf{Chart and scientific-figure understanding.} Chart and plot question-answering benchmarks, from early
template-based suites \citep{dvqa2018,plotqa2020} to recent, broader ones
\citep{masry2022chartqa,charxiv2024,chartx2024,chartbench2024,scifibench2024}, evaluate VLMs on the figures of technical
work. CharXiv \citep{charxiv2024} shows that template-based benchmarks overestimate progress, and ChartX
\citep{chartx2024} includes heatmaps among its chart types. These benchmarks measure whether the answer is right on a
broad range of figures. ColorBench \citep{colorbench2025} targets a single low-level property.
Our design follows the latter principle for a structural property: the correct answer is fixed by construction, the
image content is characterized analytically, and a supervised classifier of the same pixels is available as a
reference, so a wrong answer can be attributed to a stage.

\textbf{Language priors and structure blindness.} VLMs fail on elementary visual tasks \citep{blindtest2024}, lean on
memorized language priors instead of the pixels \citep{vlmbiased2025,pixelspriors2025}, and the override of visual
evidence can be traced to a few attention heads \citep{visiondefault2026}. Vision--language models also
discard relational and compositional structure, behaving like bags of words on word-order-sensitive matching
\citep{winoground2022,bagofwords2023}. We show in Section~\ref{sec:report} that answers follow the label vocabulary of the prompt while the image is fixed, which is an instance of this prior-driven behavior on structured images, measured
also on property targets.

\textbf{Information present but unused.} Probing studies find that the information needed for a correct answer is
often decodable from the vision encoder or the image tokens when the generated answer is wrong
\citep{bottlenecks2025,hiddenplainsight2025}, and the framing of a question alone can shift the answer on a fixed image
\citep{tintedframes2026}. For node--link diagrams, \citet{yoshida2026nodes} show that node information is linearly available
already in the vision encoder, whereas edge information becomes linearly available only in the language model. We build on these observations with four differences. First, in Section~\ref{sec:carry}, the image content is known in closed form, so accessibility can be compared with what the image
carries. Second, the targets are property questions whose labels do not depend on a naming convention, as well as a labeled family task. Third, we measure in Section~\ref{sec:close} how much supervision, and on which parameters, closes the reporting gap. Fourth, \ours{} keeps the linear form of these readouts, so that what it reads is held by the features, and we fine-tune it with the model as a graph learner in Section~\ref{sec:compute}.

\textbf{Graphs as inputs to language and vision--language models.} Graphs are commonly given to language models as
text \citep{gpt4graph2023,talklikeagraph2023} and to VLMs as node--link drawings \citep{gita2024,visiongraph2024}. Other
works train models to recognize rendered graph features \citep{deng2024graphvis}, use the VLM as an encoder, aligner or
predictor for learning on graphs whose nodes carry images and text \citep{graphvlm2026fu}, or evaluate visual graph reasoning at scale
\citep{graphverse2026fu}. A node--link drawing is read locally, by tracing edges from a vertex. A covariance map is
read globally, as a whole-matrix pattern: a family appears as a block, a band or a collapse. Where the settings
overlap, we render the same graphs as the node--link diagrams of GITA and fine-tune both models identically,
as Appendix~\ref{app:render} describes.

\textbf{Non-image data as images.} Encoding sequences or tables as images to use vision backbones is well established,
from Gramian angular fields \citep{gaf2015} to invertible transforms paired with vision diffusion models
\citep{imagentime2024}, and \citet{visionts2025survey} survey this line. In these works the vision model is an encoder or a
generator. We ask whether a VLM can state what structure these images encode.

\textbf{Covariance maps, over-smoothing and graph foundation models.} Repeated message passing drives node
representations toward a low-rank state \citep{oono2020oversmoothing}, and \citet{roth2023oversmoothing} identify rank
collapse of the node representations as the shared cause of over-smoothing and over-correlation in message-passing
networks \citep{kipf2017gcn}. The covariance of these representations across propagation depth is the series we
render. Graph foundation models must bridge heterogeneous input feature spaces across datasets \citep{graphfm2024}, and
\citet{eliasof2026allin} form covariance maps of projected features to do so. A VLM that reads these maps would be a natural interface to these diagnostics.

\textbf{Expressivity and spectral methods.} The expressive power of message passing is bounded by the one-dimensional
Weisfeiler--Leman test \citep{xu2019gin,morris2019wl}, and standard message passing cannot count connected substructures of three or more nodes, such as
triangles, as induced subgraphs \citep{chen2020count}. Spectral networks filter in the Laplacian eigenbasis
\citep{bruna2014spectral,defferrard2016chebnet}. We use this lens to characterize a rendering, not to design a
network: in expectation and for one-hot features, the covariance panels carry even powers of the propagation operator, and the family of cross-depth maps carries every power up to twice the rendering depth, as shown in Propositions~\ref{prop:even} and~\ref{prop:bank}.

\begin{table}[h]
\centering
\caption{Positioning of this work among approaches that give graphs to language and vision--language models. $\checkmark$ marks present and $\times$ absent.}
\label{tab:positioning}
\small
\setlength{\tabcolsep}{3.5pt}
\begin{tabular}{p{6.4cm}ccccc}
\toprule
Approach & Encoding & Global & Reports & Known content & Stages separated \\
\midrule
Text serialization \citep{gpt4graph2023,talklikeagraph2023} & text & $\times$ & $\checkmark$ & $\checkmark$ & $\times$ \\
Node--link drawings \citep{gita2024,visiongraph2024} & drawing & $\times$ & $\checkmark$ & $\times$ & $\times$ \\
VLM as encoder, aligner or predictor \citep{graphvlm2026fu} & node images, text & $\times$ & $\checkmark$ & $\times$ & $\times$ \\
Visual graph reasoning \citep{graphverse2026fu} & drawing & $\times$ & $\checkmark$ & $\times$ & $\times$ \\
This work & matrix & $\checkmark$ & $\checkmark$ & $\checkmark$ & $\checkmark$ \\
\bottomrule
\end{tabular}
\end{table}

\section{Proofs}
\label{app:proofs}
This appendix proves Propositions~\ref{prop:even}--\ref{prop:reslocal}, derives the inclusion
chain on regular graphs stated in Section~\ref{sec:spectral}, and bounds how far a single projection deviates from the
expected maps that the propositions describe.

\textbf{Proof of Proposition~\ref{prop:even}.} With $\R_p=\Ahat^{p}\R_0$, $\R_0=\tfrac{1}{\sqrt h}\X\mathbf W$ and
$\Cen(\mathbf M)=\mathbf J\mathbf M$, the centering is applied after propagation, so $\Cen(\R_p)=\mathbf J\Ahat^{p}\R_0$ and
\[
\Kmat_p=\tfrac1h\,\mathbf J\Ahat^{p}\X\,\mathbf W\mathbf W^\top\X^\top\Ahat^{p}\mathbf J .
\]
The entries of $\mathbf W\in\mathbb{R}^{d\times h}$ are independent standard normal, so $\mathbb{E}[\mathbf W\mathbf W^\top]=h\mathbf I$
and $\mathbb{E}[\Kmat_p]=\mathbf J\Ahat^{p}\X\X^\top\Ahat^{p}\mathbf J$. For one-hot features, $\X=\mathbf I$ and $\X\X^\top=\mathbf I$, which gives
$\mathbf J\Ahat^{2p}\mathbf J$. On a regular graph of degree $\delta$, $\Ahat=(\mathbf A+\mathbf I)/(\delta+1)$ has the constant vector as an
eigenvector, so $\mathbf J$ commutes with $\Ahat$ and $\mathbf J\Ahat^{p}\X\X^\top\Ahat^{p}\mathbf J=\Ahat^{p}(\mathbf J\X\X^\top\mathbf J)\Ahat^{p}$.
Replacing $\Ahat$ by $-\Ahat$ leaves $\Ahat^{p}(\cdot)\Ahat^{p}$ unchanged, which is the sign blindness stated in the main
text. As Section~\ref{sec:render} states, the implementation stores $h^{-1}\Kmat_p$, which rescales every map by the same
constant and changes no spectral separation. \qed

\textbf{Proof of Proposition~\ref{prop:bank}.} The same argument applied to $\Cen(\R_p)\Cen(\R_q)^\top$ gives
$\mathbb{E}[\Cmat_{p,q}]=\mathbf J\Ahat^{p}\X\X^\top\Ahat^{q}\mathbf J$ for every pair $0\le p,q\le P$, and the proposition concerns the
span of these expected maps. For one-hot features, each of these maps
is $\mathbf J\Ahat^{p+q}\mathbf J$, and symmetrizing leaves it unchanged because $\Ahat$ is symmetric. As $p+q$ ranges over
$\{0,1,\dots,2P\}$, the span is $\{\mathbf J\,\phi(\Ahat)\,\mathbf J\}$ over the polynomials $\phi$ of degree at most $2P$. The
standard maps have $p=q$, so they reach only the degrees $0,2,\dots,2P$, that is, the even polynomials. The rendering
appends only $\Cmat_{0,1}$ and $\Cmat_{1,2}$, so for $P=3$ it reaches the degrees $0$ to $4$ and $6$, but not $5$. \qed

\textbf{Proof of Proposition~\ref{prop:reslocal}.} A panel with $\rho$ rendered rows assigns each row to a block of
$\lfloor n/\rho\rfloor$ or $\lceil n/\rho\rceil$ consecutive nodes, and any pooling that maps a block to one row and one
column, including the box average and the nearest-neighbor sampling of the renderer, gives all nodes of a block the
same rendered row and column in every panel. At most $\rho$ rows are distinct, so
at most $\rho$ of the $n$ nodes can be told apart, a fraction $\rho/n$. The bound is loose: a node is individually
resolvable only if its block contains no other node, which holds for $2\rho-n$ blocks when $n<2\rho$ and for none when
$n\ge2\rho$. For a node-level quantity $g_i$, an estimator that locates node $i$ only by its rendered row and column
sees the same pixels for all nodes of a block, so its estimate $c$ is constant on each block $B$, and
$\sum_{i\in B}(c-g_i)^2\ge\sum_{i\in B}(g_i-\bar g_B)^2$ with $\bar g_B$ the block mean, because the mean minimizes the left
side. This holds for every estimator whose estimate for a node depends only on the image and on the rendered row and column of that node. An estimator that also uses the index of the node can vary its estimate within a
block, but only through information that is not in the image, such as a prior tied to the node order. A bound for each
node separately does not follow, because a node whose value
is close to the estimate of its block has a small error. \qed

The recovery experiment of Appendix~\ref{app:resolution} tests Proposition~\ref{prop:reslocal} on stochastic block models with
four communities, eight seeds and $\rho=32$, under both pooling models, and that appendix gives its
protocol and results.

\textbf{The inclusion chain on regular graphs.} For comparison with message passing, let $\mathrm{MP}_1$ denote the graph pairs that a network with constant input
features bounded by 1-WL can separate, and let $\mathrm{Diag}$, $\mathrm{Cross}$ and $\mathrm{Spec}$ denote those that
spectral classifiers of the expected standard maps, of the expected cross-depth maps and of $\mathbf A$ can separate.
$\mathrm{Diag}$ and $\mathrm{Cross}$ concern the covariance panels only. Because the family contains the standard maps,
$\mathrm{Diag}\subseteq\mathrm{Cross}$ for all graphs and features. On regular graphs with one-hot features for the maps, we
show that $\mathrm{MP}_1\subseteq\mathrm{Diag}\subseteq\mathrm{Cross}=\mathrm{Spec}$. On a $\delta$-regular graph, $\Ahat=(\mathbf A+\mathbf I)/(\delta+1)$ commutes with
$\mathbf J$ and satisfies $\Ahat\mathbf 1=\mathbf 1$. With one-hot features, $\mathbb E[\Kmat_0]=\mathbf J$ has $n-1$ unit
eigenvalues, and $\operatorname{tr}\mathbb E[\Kmat_1]=\operatorname{tr}(\Ahat^{2})-1=\frac{n}{\delta+1}-1$, because
$\operatorname{tr}\mathbf A^{2}=n\delta$ and $\operatorname{tr}\mathbf A=0$. The expected spectra therefore fix $n$ and $\delta$, which is
all that 1-WL with constant initial colors distinguishes among regular graphs, so $\mathrm{MP}_1\subseteq\mathrm{Diag}$.
Every expected map is then a polynomial in $\Ahat$ on the complement of $\mathbf 1$, whose spectrum is fixed by that of
$\mathbf A$, which gives $\mathrm{Cross}\subseteq\mathrm{Spec}$. Conversely, the spectrum of $\mathbb E[\Cmat_{0,1}]=\mathbf J\Ahat\mathbf J$ consists of the eigenvalue $0$
on $\mathbf 1$ and the other $n-1$ eigenvalues $\mu_j$ of $\Ahat$ on its complement, and removing one eigenvalue $0$ from it leaves the $\mu_j$. Together with $\delta$, which the
expected spectra fix, they give the spectrum of $\mathbf A$ through $\lambda_j=(\delta+1)\mu_j-1$, so
$\mathrm{Cross}=\mathrm{Spec}$. The inclusion $\mathrm{Diag}\subseteq\mathrm{Cross}$ holds because the family contains the
standard maps. Beyond regular graphs, spectral classifiers are not comparable with 1-WL, because cospectral graphs can
differ in degree sequence.

\textbf{The expected standard maps separate the CSL classes.} For $C_{41}(1,k)$ the non-trivial eigenvalues of $\Ahat$ are
$\mu_j(k)=\bigl(1+2\cos(2\pi j/41)+2\cos(2\pi jk/41)\bigr)/5$ for $j=1,\dots,40$, and $\mathbb E[\Kmat_1]=\mathbf J\Ahat^{2}\mathbf J$
has the eigenvalues $\mu_j(k)^2$. With $\zeta=e^{2\pi i/41}$, each $\mu_j(k)=\sigma_j(\mu_1(k))$, where $\sigma_j$ is the
automorphism $\zeta\mapsto\zeta^{j}$ of $\mathbb Q(\zeta)$. Suppose two classes $k\neq k'$ had the same multiset
$\{\mu_j^2\}$. Then $\mu_1(k')=\pm\mu_m(k)$ for some $m$, and applying every $\sigma_j$ gives $\{\mu_j(k')\}=\pm\{\mu_j(k)\}$ as
multisets, with one sign for all $j$, because $jm$ runs over all non-zero residues modulo the prime $41$. The sign $+$
is impossible. The primitive roots $\zeta,\zeta^{2},\dots,\zeta^{40}$ are linearly independent over $\mathbb Q$, and
$\mu_1(k')=\mu_m(k)$ therefore forces the exponent sets $\{\pm1,\pm k'\}$ and $\{\pm m,\pm mk\}$ to coincide modulo $41$,
which gives $m\equiv\pm1$ and $k'\equiv\pm k$, or $mk\equiv\pm1$ and $k'\equiv\pm m\equiv\pm k^{-1}$. No two of the ten values
of $k$ are related in this way, because their classes $\{\pm k,\pm k^{-1}\}$ modulo $41$ are disjoint, for example
$\{2,20,21,39\}$ for $k=2$ and $\{9,32\}$ for $k=9$. The sign $-$ contradicts $\sum_j\mu_j=\operatorname{tr}\Ahat-1=36/5>0$, which holds for both
classes. The expected standard maps therefore separate the ten classes, and in exact expectation
$\mathrm{Diag}=\mathrm{Cross}=\mathrm{Spec}$ on CSL. With finitely many projections, the cross-depth maps keep more of this separation than the standard maps, as
Table~\ref{tab:csl} shows.

\textbf{The error of one projection.} The propositions describe expected maps, whereas the models see one projection. Write
$\mathbf W=[\mathbf w_1,\dots,\mathbf w_h]$ with independent columns $\mathbf w_j\sim\mathcal N(0,\mathbf I_d)$ and
$\mathbf z_j=\mathbf J\Ahat^{p}\X\mathbf w_j$. Then $\Kmat_p=\tfrac1h\sum_{j=1}^{h}\mathbf z_j\mathbf z_j^\top$ is the
sample covariance of $h$ independent Gaussian vectors with covariance $\bm\Sigma_p=\mathbb E[\Kmat_p]$. For sample
covariances of this form, \citet{koltchinskii2017concentration} show that
\[
\mathbb E\,\|\Kmat_p-\bm\Sigma_p\|\asymp\|\bm\Sigma_p\|\max\Big(\sqrt{\tfrac{r(\bm\Sigma_p)}{h}},\ \tfrac{r(\bm\Sigma_p)}{h}\Big),
\qquad r(\bm\Sigma)=\frac{\operatorname{tr}\bm\Sigma}{\|\bm\Sigma\|},
\]
in the operator norm and up to absolute constants, with matching upper and lower bounds, where $r(\bm\Sigma)$ is the
effective rank. Averaging $m$ independent
projections replaces $h$ by $mh$. For one-hot features $\bm\Sigma_0=\mathbf J$, so $r(\bm\Sigma_0)=n-1$, and at the
projection width $h=64$ of the rendering, the relative error of one $\Kmat_0$ is of order one for graphs of $30$ to $80$ nodes. For
$p\ge1$, $r(\bm\Sigma_p)\le n-1$, and it decreases as the spectrum of $\Ahat$ decays. The $16$-dimensional features of
the main tasks give maps of effective rank $1$ to $6$, and the measured error of one map follows the same rate.
It lies between $0.27$ and $0.38$ for $\Kmat_0$, as Table~\ref{tab:oneproj} reports, and between $0.13$ and $0.30$ for $\Kmat_1$ to $\Kmat_3$. The cross-depth maps are
off-diagonal blocks of the sample covariance of the stacked vectors $(\mathbf z^{(p)}_j,\mathbf z^{(q)}_j)$, so their error is
bounded by that of the joint covariance and obeys the same rate. This is why the separation of Table~\ref{tab:csl} needs many averaged projections, as Table~\ref{tab:projsweep} shows.

\section{Ablations of the cross-depth maps and of the projection}
\label{app:crossdepth}
\begin{figure}[h]
\centering
\includegraphics[width=0.55\textwidth]{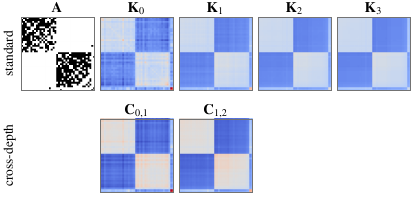}
\caption{The cross-depth panels add the odd powers of the propagation operator to the even powers of the standard panels: for one-hot features, in expectation, $\Kmat_p\sim\Ahat^{2p}$ and $\Cmat_{p,q}\sim\Ahat^{p+q}$, as Propositions~\ref{prop:even} and~\ref{prop:bank} show. We draw the panels of the bottleneck graph of \Cref{fig:families}, colored as there.}
\label{fig:method}
\end{figure}

Proposition~\ref{prop:bank} shows that the cross-depth maps reach the odd operator powers, and Figure~\ref{fig:method}
shows them on one graph. We ablate the cross-depth maps and the number of averaged projections on CSL, where the
cross-depth maps raise a linear classifier of the map spectra from $0.61$ to $0.92$ with $24$ projections, and the number
of projections on the main tasks. In exact expectation, the standard maps already separate the CSL classes, as
Appendix~\ref{app:proofs} shows. The spectrum of a map lists all $41$ of its eigenvalues in decreasing order. Each map is first averaged over the projections, and a cross-depth map $\Cmat_{p,q}$ with $p<q$, which is not symmetric for a finite projection, enters through its symmetric part $(\Cmat_{p,q}+\Cmat_{p,q}^\top)/2$.

\begin{table}[h]
\centering
\caption{CSL accuracy (ten classes, one-hot features, random guessing $0.10$) of linear classifiers of the map spectra, from $24$ averaged projections or one, compared with a GCN with constant features and a classifier of the adjacency spectrum.}
\label{tab:csl}
\small
\setlength{\tabcolsep}{4pt}
\begin{tabular}{lcc}
\toprule
Classifier & $24$ projections & $1$ projection \\
\midrule
GCN, constant features & \multicolumn{2}{c}{0.10} \\
Standard maps ($\sim\Ahat^{2p}$) & 0.61 & 0.37 \\
\ + all six $\Cmat_{p,q}$ ($\sim\Ahat^{p+q}$) & 0.92 & 0.52 \\
\midrule
Adjacency spectrum & \multicolumn{2}{c}{1.00} \\
\bottomrule
\end{tabular}
\end{table}

\textbf{Where the cross-depth maps matter.} On Erd\H{o}s--R\'enyi graphs, the spectral moments of the adjacency matrix beyond the first, which is zero, grow with the edge
density in expectation, and the standard maps therefore already read a label defined by an odd moment ($\sum_i\lambda_i^3$) with accuracy $0.836$,
and adding the cross-depth maps changes the accuracy by at most $0.011$. The cross-depth maps matter for classes that
share their low-order even moments and differ in the full spectrum, of which the CSL graphs of Table~\ref{tab:csl} are
the canonical case.

\textbf{Number of averaged projections.} With one-hot features, the cross-depth maps separate the CSL classes increasingly well as projections are averaged and
the maps approach their expectation, reaching $0.92$ from $16$ projections.  Table~\ref{tab:projsweep}
gives the full results behind Table~\ref{tab:csl}, on the same CSL graphs and classifiers, with the number of averaged
projections varied from $1$ to $24$.

\begin{table}[h]
\centering
\caption{CSL accuracy of the spectral classifiers with one-hot features as a function of the number of averaged projections. Random guessing scores $0.10$.}
\label{tab:projsweep}
\small
\setlength{\tabcolsep}{5pt}
\begin{tabular}{lcccccc}
\toprule
Projections averaged & 1 & 2 & 4 & 8 & 16 & 24 \\
\midrule
Standard maps & 0.37 & 0.47 & 0.63 & 0.66 & 0.63 & 0.61 \\
With cross-depth maps & 0.52 & 0.59 & 0.82 & 0.87 & 0.92 & 0.92 \\
\bottomrule
\end{tabular}
\end{table}

\textbf{Number of projections on the main tasks.} On the tasks that carry the main claims, linear classifiers of the
spectra of one projection separate the families and the property levels as well as classifiers of the expected maps, as Table~\ref{tab:oneproj} shows. The regime of Table~\ref{tab:csl}, one-hot features on regular graphs, is where one
projection is farthest from its expectation. To test the main tasks, we draw new graphs from our generators
($40$ per family for the seven-way task, $40$ per level for each property task). We compute the standard maps from one
projection with the seed used for the renderings, from $24$ averaged projections and in closed form, as
Proposition~\ref{prop:even} shows, and train the same linear spectral classifier on each, with five-fold cross-validation
over three fold seeds on identical folds. The paired gap is at most $0.025$, on community count, and the relational families are recalled perfectly from one projection. The relative Frobenius error of
one map, median over graphs, lies between $0.13$ and $0.38$ over $\Kmat_0$ to $\Kmat_3$ and between $0.27$ and $0.38$ for the
$\Kmat_0$ of Table~\ref{tab:oneproj}, and averaging over $24$ projections divides
this error by about $\sqrt{24}$, the $h^{-1/2}$ rate of the operator-norm bound of Appendix~\ref{app:proofs}.  These supervised classifiers of the map
spectra show that the information survives in one rendered map.

\begin{table}[h]
\centering
\caption{Linear classifiers of the spectra of the standard maps on the main tasks, from one projection, from $24$ averaged
projections and from the expected maps, and the relative error of one projection. The gap is the expected maps minus one projection, computed before rounding.}
\label{tab:oneproj}
\small
\setlength{\tabcolsep}{4pt}
\begin{tabular}{lccccc}
\toprule
Task (random guessing) & One projection & $24$ projections & Expected & Gap & Error of $\Kmat_0$ \\
\midrule
Seven-way ($0.14$) & $0.995$ & $0.987$ & $0.985$ & $-0.011$ & $0.27$ \\
Density ($0.33$) & $0.983$ & $0.992$ & $0.994$ & $+0.011$ & $0.36$ \\
Bottleneck width ($0.33$) & $0.969$ & $0.978$ & $0.981$ & $+0.011$ & $0.34$ \\
Community count ($0.33$) & $0.872$ & $0.903$ & $0.897$ & $+0.025$ & $0.38$ \\
\bottomrule
\end{tabular}
\end{table}

\section{Construction cost}
\label{app:cost}
The depth series costs $O(ndh+Pn^2h)$ time for $P$ depths and projection width $h$, and the cross-depth maps
cost $O(ndh+P^2n^2h)$. The term $O(ndh)$ is the projection of the $d$ input features. The quadratic dependence on $n$ is inherent to an $n\times n$ image. As Table~\ref{tab:cost} shows, the measured cost follows this dependence: time and memory grow about as
$n^2$, as the $n\times n$ panels require. We time the construction of
one rendering with $P=3$ depths, projection width $h=64$ and $16$ input features, as the mean over three
Erd\H{o}s--R\'enyi graphs on a CPU without a thread limit. The timed stage builds the matrices $\Ahat$ and
$\Kmat_0,\dots,\Kmat_3$, without the cross-depth maps or the drawing of the image, and the memory is the peak of
allocated arrays.

\begin{table}[h]
\centering
\caption{Wall-clock time and peak memory of constructing one covariance-map rendering, by number of nodes $n$.}
\label{tab:cost}
\small
\begin{tabular}{rrr}
\toprule
$n$ & Time (s) & Peak memory (MB) \\
\midrule
256 & 0.001 & 2.2 \\
512 & 0.004 & 8.5 \\
1024 & 0.025 & 33.6 \\
2048 & 0.089 & 134.3 \\
4096 & 0.381 & 537.0 \\
\bottomrule
\end{tabular}
\end{table}

\section{Image resolution and per-node recovery}
\label{app:resolution}
Propositions~\ref{prop:even} and~\ref{prop:bank} describe the maps as matrices, but an image has finitely many
pixels: a panel with $\rho$ rendered rows pools several nodes into one row once $n>\rho$, and pooled nodes look
identical, as \Cref{sec:render} notes.

\begin{proposition}[Resolution limit]
\label{prop:reslocal}
Let $n\ge\rho$, and let rasterization map each block of $\lfloor n/\rho\rfloor$ or $\lceil n/\rho\rceil$ consecutive rows,
and the same columns, of every panel to one rendered row and column, by block averaging or by nearest-neighbor
sampling. Then the $n$ nodes share at most $\rho$ distinct rows, and when $n\ge2\rho$ no node has a row of its own.
Consequently, any estimator that locates a node only by its rendered row and column gives all nodes of a block $B$ the
same estimate of a node-level quantity $g_i$, such as $\Kmat_p[i,i]$, and, summed over $B$, its squared error is at least
$\sum_{i\in B}(g_i-\bar g_B)^2$ for the block mean $\bar g_B$.
\end{proposition}

\noindent The proof in Appendix~\ref{app:proofs} formalizes this argument. For $n\le\rho$ every node is resolvable
at the rendered resolution, which covers most graph-level benchmark graphs, as the end of this section details, and a model that resizes the image sees fewer pixels.
With the recovery experiment below, we show that per-node community recovery falls toward the accuracy of random guessing as
more nodes share a rendered row, in agreement with Proposition~\ref{prop:reslocal}. We draw stochastic block models with four equal communities
(within- and between-community edge probabilities $0.30$ and $0.02$), $n$ from $64$ to $2{,}048$ nodes and eight seeds.
Node features are the center of their community plus Gaussian noise ($16$ dimensions, noise scale $0.8$), so the covariance
maps reflect the communities, and the node order is a random permutation, so that the position in the image does not
reveal the community. We compute the depth-1 map $\Kmat_1$ and pool it to $\rho=32$ rendered rows by block averaging.
A nearest-centroid classifier assigns each node to the community whose mean row is closest to the row of the node, using the
true communities to form the centroids, and is scored on all nodes. It therefore measures what the rows retain, not
what a trained model could learn. At full resolution the classifier recovers the communities almost perfectly ($0.99$ at
$n=64$ and $1.00$ from $n=256$). After pooling, recovery falls from $0.60$ at $n/\rho=2$ to $0.30$ at $n/\rho=64$, compared with
$0.25$ for random guessing. With the nearest-neighbor subsampling that the renderer itself performs, it falls from
$0.59$ to $0.27$. The random order matters: nodes that share a rendered row then come from different
communities, whereas an order sorted by community would keep them together.  A model that resizes the image sees fewer pixels than the renderer draws: the $224$-pixel input of the pixel
classifier keeps about $45$ columns per panel, because the five panels are tiled side by side, so its columns pool
nodes once $n$ exceeds that width.

The panels of the whole-graph rendering have about $360$ rows. On the official splits, the share of graphs with at most $360$ nodes is $98.2\%$ on Peptides, $98.6\%$ to $99.2\%$ on ECHO-diameter, and $100\%$ on ECHO-energy and MUTAG.

\section{Experimental settings}
\label{app:setup}
This appendix gives the protocols behind every result in the paper and states the supervision each measurement receives.

\textbf{Rendering.} Each graph is rendered as one image with five panels side by side, the adjacency matrix
$\mathbf A$ and the covariance maps $\Kmat_0,\dots,\Kmat_3$ ($P=3$, projection width $h=64$), at about
$1{,}410\times360$ pixels (width by height, as for every image size in this paper). The adjacency panel uses a gray scale, and the covariance panels use the viridis color map on
a scale shared by the four panels of one image. Each panel carries a short title naming the panel (for example ``K0
(hop 0)'') and a color bar. No family name, node count or seed appears on any image. Cross-depth renderings append
the signed panels $\Cmat_{0,1}$ and $\Cmat_{1,2}$ on a diverging color scale.

\textbf{Tasks.} The seven-way generator task uses ten graphs per family ($N=70$), with the generators of
Section~\ref{sec:carry}. The within- and between-block edge probabilities of the block models are $0.35$ and $0.03$
(community), $0.50$ and $0.005$ (homophilic) and $0.02$ and $0.25$ (heterophilic). The three property tasks use $40$
graphs per level ($N=120$ each). \emph{Density} draws Erd\H{o}s--R\'enyi graphs with $n=30$ nodes and edge probability
uniform in $[0.12,0.5]$, labeled by tertiles of the number of closed four-step walks $\operatorname{tr}(\mathbf A^4)$,
which grows with the number of edges, and each class takes the $40$ lowest graphs of its tertile. The prompt asks the
model to judge the number of edges as few, medium or many. On these $120$ graphs the labels coincide with
edge-count tertiles, with classes spanning $48$--$85$, $112$--$135$ and $160$--$190$ edges, so the question the model is
asked has the same answer as the label. \emph{Bottleneck} joins two $12$-node cliques by $1$, $3$ or $6$ bridges.
\emph{Community} draws stochastic block models with $2$, $3$ or $4$ equal blocks ($p_{\text{in}}=0.45$,
$p_{\text{out}}=0.04$) under a random relabeling of the nodes, so the number of blocks is not visible in the node
order. The property images are drawn without panel titles or color bars. CSL uses the ten $4$-regular circulant
classes $C_{41}(1,k)$ with $k\in\{2,3,4,5,6,9,11,12,13,16\}$, twenty instances each.
The seven-way generators draw a size $n$ uniformly from $30$ to $80$, the number of nodes of the community, random, cycle, homophilic and heterophilic graphs, and $16$-dimensional node features. Community uses $\max(2,\min(5,\lfloor n/12\rfloor))$ blocks, and the homophilic and heterophilic models use $\max(2,\min(4,\lfloor n/15\rfloor))$ blocks, of equal size up to the remainder, which the last block takes. Random is an Erd\H{o}s--R\'enyi graph with edge probability $\max(0.06,\min(0.18,6/n))$, cycle is the cycle on $n$ nodes, and tree is the balanced tree with branching factor $3$ and height $3$ ($40$ nodes). Bottleneck joins two cliques of $\lfloor n/2\rfloor$ nodes, from which every edge is removed with probability $0.3$, by a path through two bridge nodes ($2\lfloor n/2\rfloor+2$ nodes). The node features depend on the family: standard Gaussian for random, sinusoidal position codes for cycle, depth, degree and breadth-first rank for tree, and block or side indicators with structural features for the block models and bottleneck, with Gaussian noise of standard deviation $0.05$ to $0.25$. In the property tasks, the node features are standard Gaussian.

\textbf{Zero-shot models.} Technical reports describe Qwen2.5-VL \citep{qwen25vl}, Qwen3-VL \citep{qwen3vl}, Gemma~4 \citep{gemma4},
the Llama~3 models \citep{llama3}, SmolVLM \citep{smolvlm}, Nemotron Nano V2 VL \citep{nemotronnanov2vl}, Kimi-K3
\citep{kimik3} and GPT-4o \citep{gpt4o2024}, and model cards describe the other models. Every zero-shot answer comes from one image and one prompt, with no labeled examples, and
an answer that does not parse is scored wrong. Each query is answered once, and the Wilson intervals therefore cover the
sampling of queries but not decoding noise, and the locally run models decode greedily. The eight models in the top
block of Table~\ref{tab:zeroshot} receive the structured prompt below, which asks for panel-by-panel observations
before the answer and lists a one-line description of each family. The frontier models and the model families of
Figure~\ref{fig:scaling} receive the short prompt below. Their images are submitted under neutral names that do not reveal the family, and hosted open models
are queried at temperature $0.2$. The bottom block of Table~\ref{tab:zeroshot} uses an independent draw of graphs from
the same generators, except that $48$ answers of GPT-4o and GPT-4.1 come from the images and prompt of the top block. For these two models,
accuracies and intervals are computed on the $N=68$ queries they received. Of their $48$ answers to the images and prompt of the top block, each of the two models answers $30$ correctly, and of their $20$ relational queries none. The pixel classifier scores $0.94$ to $0.99$ on the two query sets, as Appendix~\ref{app:paired} shows. The label-vocabulary experiment of Section~\ref{sec:report} keeps the images fixed and
changes only the list of candidate labels. To measure the effect of the prompt on one model, Qwen3-VL-8B answers the
same $70$ default-order images with both prompts. It scores $0.14$ with the structured prompt, answering community for
$67$ images, and $0.37$ with the short one ($[0.27, 0.49]$), answering homophilic for $43$. Its $9$ of $20$ correct
relational answers under the short prompt are all on homophilic graphs, and it answers $0$ of $10$ heterophilic and $0$
of $10$ bottleneck graphs correctly, so these answers follow its new dominant answer and not the structure. No answer
is unparsed.

The short prompt reads:

\begin{quote}\small\ttfamily
This image shows an adjacency matrix (A, greyscale) and node-covariance heatmaps K0,K1,K2,K3 for one graph. Classify
the graph family. Choose exactly one of: community, random, cycle, tree, bottleneck, homophilic, heterophilic. Reason
briefly, then end with one final line exactly: family=<label>
\end{quote}

The structured prompt (abridged only by removing the answer template) reads:

\begin{quote}\small\ttfamily
You are analyzing a graph-derived visualization. The image is a standard RGB figure with labeled heatmap panels. It
is not a raw multi-channel tensor. Panels: A: adjacency matrix. K0: ALL-IN-style node-node covariance from randomly
projected node features. K1, K2, K3: covariance maps after 1, 2, and 3 graph propagation steps. Do not classify the
graph immediately. First inspect the panels one by one. [...] Rubric: community: persistent block-diagonal structure
in K maps. random: weak/no stable structure, noisy maps, or rapid collapse to uniformity. cycle: banded or ring-like
adjacency/covariance patterns, not block communities. tree: sparse branching structure, no dense communities,
hierarchical/path-like structure. bottleneck: two dense regions connected by a narrow bridge; weak cross-block mixing.
homophilic: adjacency and covariance similarity agree. heterophilic: adjacency and covariance similarity disagree. The
most important clue is how the covariance maps change from K0 to K3. Do not classify from K0 alone.
\end{quote}

\textbf{Pixel classifiers.} The pixel classifier is a logistic regression on frozen ImageNet ResNet-18 features
($224\times224$ input, $512$ dimensions) or a convolutional network trained from scratch ($384\times96$ input,
Adam with learning rate $10^{-3}$ and weight decay $10^{-4}$, cosine schedule, batch size $32$, $40$ epochs). It is
trained on $294$ labeled images and tested on $126$ held-out images (stratified split, seed $0$), or, for the paired
comparison, on the zero-shot query images after the overlap removal of Appendix~\ref{app:paired}. It is fully
supervised: this is the reference for what the image carries, not a competitor of the zero-shot models.

\textbf{Linear probes and few-shot readouts on VLM features.} The probes use SmolVLM2-2.2B, Qwen3-VL-8B,
Qwen3.5-9B, Gemma-4-E4B, Llama-3.2-11B and Nemotron-Nano-12B-VL. Features are the mean over image-token positions of the
hidden states of a layer. The accessibility probes of Section~\ref{sec:access} are linear classifiers trained on labeled
features, and the same probe trained on shuffled labels tests whether a probe fits noise. On SmolVLM2-2.2B, the probe classifies $0.96$ to $0.98$ of the $126$ held-out renderings at every stage of the model, as Table~\ref{tab:panels} shows. The few-shot readout of
Section~\ref{sec:close} uses the middle layer of SmolVLM2-2.2B (layer $12$ of $24$) and a logistic regression
($C=1$, no feature scaling). For each of the $50$ draws, $k$ examples per family are taken at random from a pool of
twenty per family, disjoint from the $70$ test images on which accuracy is measured. The draws are nested across $k$. Over the
draws, 95\% of the accuracies lie between $0.81$ and $0.95$ with one example per family and between $0.89$ and $1.00$
with four.  The Qwen3-VL-8B probe pools the image-token states of each of layers $0$, $9$, $18$, $27$ and $36$ of $36$\ separately by their mean, standardizes
the features and fits a logistic regression ($C=1$). It is trained on $30$ fresh graphs per family rendered with the
same node-order type and tested on the $70$ query graphs of Section~\ref{sec:report}, rendered again, in the
default order and in the first random order, the images on which Qwen3-VL-8B gives the answers of \Cref{tab:probezs}. In the node-order study, the $70$ query graphs are also rendered under
three random node orders. Qwen3-VL-8B answers them with the structured prompt, and the pixel classifier, trained on
$30$ fresh graphs per family rendered with the same order type, scores $0.957$, $0.943$ and $0.971$ on them.

\textbf{Fine-tuning.} The study of Appendix~\ref{app:crossmodel}, which varies where the
model is adapted, trains low-rank adapters on one part of the model at a time (head only, language model, connector,
vision encoder, all). It uses five synthetic property tasks (edge density, bottleneck width, community count, hubs
and triangles), generated separately from the property questions of Table~\ref{tab:prop} with their own parameter
ranges, with $900$ training images per task and $8$ epochs. Every configuration trains a linear head on the
mean-pooled image-token features of the last layer, reports the final epoch, and is tested on $300$ in-distribution
images and on two shifted sets of $300$ images (recolored renderings and larger graphs), over three seeds. Each of these tasks has three classes, and every graph has $16$ standard normal node features and a random node order. Edge density uses an Erd\H{o}s--R\'enyi graph with $26$ to $34$ nodes and an edge probability in $[0.12,0.22]$, $[0.28,0.38]$ or $[0.46,0.56]$. Bottleneck width joins two cliques of $10$ to $16$ nodes by $1$ to $2$, $4$ to $6$ or $9$ to $14$ draws of a random edge between them. Community count uses a stochastic block model with $33$ to $40$ nodes in $2$, $3$ or $4$ equal blocks, a within-block probability in $[0.40,0.52]$ and a between-block probability in $[0.02,0.06]$. Triangles uses a Watts--Strogatz graph with $26$ to $34$ nodes and $6$ neighbors per node, whose rewiring probability in $[0.02,0.10]$, $[0.25,0.40]$ or $[0.75,0.95]$ decreases the number of triangles. Hubs uses a $4$-regular graph, an Erd\H{o}s--R\'enyi graph with edge probability $4/n$, or a Barab\'asi--Albert graph with $2$ edges per new node, on $26$ to $34$ nodes, which increases the spread of the degrees. The larger graphs have $44$ to $56$ nodes, $50$ to $64$ for community count, and cliques of $22$ to $30$ nodes for bottleneck width. \ours{} of Section~\ref{sec:compute} is
Qwen3-VL-8B with low-rank adapters on all modules (rank $32$, learning rate $10^{-4}$, effective batch size $8$,
warm-up over $6\%$ of the steps, weight decay $0.01$, $10$ epochs) and a regression or classification head,
trained on the rendered benchmark graphs. On ECHO-energy it uses $12{,}000$ training and $2{,}500$ test graphs drawn at
random from the official splits. On ECHO-diameter and Peptides, it uses the full official training and test splits, the
same graphs as the GNNs. These \ours{} models follow one recipe on all four benchmarks: a fixed schedule without a validation split, with the
final epoch reported, over three training seeds on the ECHO tasks and one on Peptides. On ECHO-energy, the three seeds give
test mean absolute errors (MAE) of $0.00767$, $0.00744$ and $0.00750$, and on ECHO-diameter $0.01357$, $0.01387$ and $0.01358$. One \ours{} model on ECHO-energy trains
in about five hours on one NVIDIA B200 GPU. It trains about $105$ million parameters of Qwen3-VL-8B ($104{,}999{,}937$ on ECHO-energy: adapters on
$368$ linear layers and the head), whereas each GNN of the panel has hidden width $128$, five or six layers and fewer
than one million parameters.

\textbf{GNN baselines.} The GNN panel (GCN, GAT, GatedGCN and GPS, with random-walk structural encodings) keeps the
configuration of each benchmark. On ECHO-diameter and Peptides, the epoch of each architecture is selected on validation, results
are averaged over two seeds, and the architecture with the best test score is reported. On these benchmarks the panel row
is therefore an optimistic best-of-panel reference, whereas the tuned GNNs of Appendix~\ref{app:tuned} are selected on validation. For ECHO-energy, the panel is trained on the same $12{,}000$ training graphs as \ours{}, selected on the
full official validation split, and tested on its $2{,}500$ test graphs, over three seeds. Before training, the
targets of the selected graphs are verified to be identical to the targets of \ours{}. The GNNs we tune on the ECHO tasks are
described in Appendix~\ref{app:tuned}.

\textbf{Compute.} The paired pixel classifier, the support-set draws, the permutation study, the matched GNN panel and the
per-panel probes ran on single NVIDIA B200 GPUs. The other fine-tuning, GNN training and part of the probing ran on
cluster GPUs.

\subsection{The pixel classifier on the zero-shot query images}
\label{app:paired}
In the paired comparison of Section~\ref{sec:report}, the zero-shot models and the
pixel classifier are scored on the same seventy query images. The pixel classifier scores between $0.94$ and $0.99$ in
every combination of query set and training pool, as Table~\ref{tab:paired} shows, and it answers every relational query correctly. It is trained on separately rendered images, and every training image that shows the same
graph as a query (same family, generator seed and size) is removed first: from the pool of $294$ images, $16$ for the Table~\ref{tab:zeroshot}
queries and $49$ for the frontier queries, and from the pool of $210$, $21$ for each, leaving no overlap. We train it on two pools that differ in the rendering
setup, namely the node order and the projection seed, so that a match or mismatch of the setup does not explain the result. Its
few errors are community graphs and, for the convolutional network, two bottleneck graphs. Every one of the five
network seeds misses the same number of queries, although their predictions differ.

\begin{table}[h]
\centering
\caption{Accuracy of the pixel classifier on the zero-shot query images, by the rendering setup of its training images. A matched pool shares the setup of the queries.}
\label{tab:paired}
\small
\setlength{\tabcolsep}{3.5pt}
\begin{tabular}{llccc}
\toprule
Queries & Training pool & $n_{\text{train}}$ & ResNet-18 & CNN \\
\midrule
Top block, Table~\ref{tab:zeroshot} & other setup & 278 & 0.971 & 0.943 \\
 & matched & 189 & 0.957 & 0.971 \\
\midrule
Frontier block & matched & 245 & 0.986 & 0.986 \\
 & other setup & 189 & 0.971 & 0.986 \\
\bottomrule
\end{tabular}
\end{table}

\section{Probes, pixel classifiers and their ablations}
\label{app:probes}

\subsection{Probes on two models of the zero-shot table}
\label{app:probetab2}
We show that probes on the features of both models
classify nearly all query images at every probed layer except the input layer of Llama, while the zero-shot answers of the
same models are right on few of them, as Table~\ref{tab:probetab2} shows. We apply the probe of Section~\ref{sec:access} unchanged
(mean-pooled image-token hidden states, standardized, logistic regression with $C=1$) to Llama-3.2-11B-Vision and
Nemotron-Nano-12B-VL, at five language-model layers, and test it on the $70$ query images of the top block of
Table~\ref{tab:zeroshot}. The primary training set is the $189$ images of the same rendering setup that remain after
removing every graph shared with a query, as Appendix~\ref{app:paired} describes. A second training set of $210$ separately rendered
graphs gives the same result ($69$ or $70$ of $70$ for Llama from its second probed layer, $68$ to $70$ for Nemotron).
Llama reads the image through cross-attention, so its language-model sequence holds one image token, whose input
embedding is the same for every image: at layer $0$ the probe therefore scores at the level of random guessing ($10$ of $70$) by construction,
and the vision tokens that the language model attends to give $68$ of $70$. Probes trained on shuffled labels average
$0.12$ to $0.18$.

\begin{table}[h]
\centering
\caption{Probe accuracy (correct of $70$) on the features of two models of Table~\ref{tab:zeroshot}, by language-model layer, compared with their zero-shot answers on the same images.}
\label{tab:probetab2}
\small
\setlength{\tabcolsep}{4pt}
\begin{tabular}{lcccccc}
\toprule
Model (layers) & \multicolumn{5}{c}{Probe, by layer} & Zero-shot \\
\midrule
Llama-3.2-11B ($0,10,20,30,40$) & $10$ & $70$ & $70$ & $70$ & $70$ & $13$ \\
Nemotron-Nano-12B-VL ($0,15,31,46,62$) & $67$ & $67$ & $68$ & $67$ & $68$ & $12$ \\
\bottomrule
\end{tabular}
\end{table}

The probes are right on all $20$ relational images at every layer except layer $0$ of Llama, while the zero-shot answers
of the two models are right on $1$ and $0$ of them. The zero-shot answers come from the hosted models of the providers, and the probes from the
public weights in bfloat16. For Llama, the probe uses the public copy \texttt{unsloth/Llama-3.2-11B-Vision-Instruct} of the official
weights, whose shard sizes and index equal those of the official release.  For Qwen3-VL-8B and
SmolVLM2-2.2B, the probes and the zero-shot answers come from the same local weights, and the gap is of the same size:
the probe on Qwen3-VL-8B classifies $67$ or $68$ of the $70$ query images, while its answers are right on $10$ and $26$ of
them under the two prompts, and the probe on SmolVLM2-2.2B classifies its held-out images at every layer, while its
zero-shot accuracy is $0.14$, the accuracy of random guessing.

\subsection{Ablation of the rendered panels}
\label{app:panels}
We show that every set of panels carries the family in the features of SmolVLM2-2.2B, at every stage of the
model, as it does for the pixel classifier. Table~\ref{tab:panels} gives these results. To this end, we blank all panels of the rendering
except a chosen set, keeping the canvas and the size of each panel fixed, extract the features of the model at every
stage, and train a linear probe on each set ($420$ graphs, $60$ per family, with $294$ for training and $126$ for
testing). These renderings, on a canvas with five fixed panel slots, are separate from the images of the pixel classifier of \Cref{sec:access}, which classifies all $126$ of its held-out images correctly. Probes trained on shuffled labels stay at the level of random guessing, and cross-validated accuracy over $25$ folds is between
$0.94$ and $1.00$ for every cell. The shuffled-label column gives the range over stages of the same probe trained on permuted labels (mean of ten permutations), and the last column is the ResNet-18 pixel classifier on the same images with its own
$70/30$ split. Because the adjacency panel alone carries the family, the sign of the operator, to which
Proposition~\ref{prop:even} shows the expected covariance panels are blind, is not needed for these tasks. Table~\ref{tab:csl} tests its role on CSL instead.

\begin{table}[h]
\centering
\caption{Ablation of the rendered panels: accuracy of a linear probe on SmolVLM2-2.2B features (range over eight stages, from the vision encoder to the last language-model layer), of the same probe on shuffled labels, and of the pixel classifier, on renderings that show only the given panels. Random guessing scores $0.14$. The pixel classifier is trained and tested on its own split of these renderings.}
\label{tab:panels}
\small
\setlength{\tabcolsep}{4pt}
\begin{tabular}{lccc}
\toprule
Panels shown & Probe & Shuffled labels & Pixel classifier \\
\midrule
$\mathbf A$ only & 0.94--0.98 & 0.14--0.17 & 1.00 \\
$\Kmat_0$ only & 0.93--0.98 & 0.15--0.18 & 0.96 \\
$\Kmat_1$--$\Kmat_3$ only & 0.95--0.98 & 0.14--0.15 & 0.98 \\
All $\Kmat$, no $\mathbf A$ & 0.97--0.98 & 0.14--0.17 & 0.99 \\
Full rendering & 0.96--0.98 & 0.14--0.17 & 0.99 \\
\bottomrule
\end{tabular}
\end{table}

\subsection{Ablation of pretraining and of the pixel layout}
\label{app:probectrl}
We test whether the probe needs pretrained visual features or the spatial layout of the pixels. We repeat the probe on the image-token features of
Qwen3-VL-8B with one change at a time, on the same $70$ query images and the same $210$ training graphs. Re-initializing
the whole vision encoder, including the connector to the language model, with the random initialization defined by the model
leaves the accuracy unchanged, as Table~\ref{tab:probectrl} shows, and gives $0.94$ to $0.97$ under a random node order. We thus show that the probe on the hidden states of the language model finds
the family without any pretraining of the visual features. A fixed random network that maps its input to many dimensions can keep the information of the input, and a trained linear readout can recover it, as in reservoir computing \citep{jaeger2001echo}, extreme learning machines \citep{huang2006elm}, random features \citep{rahimi2007random}, and graph models \citep{gallicchio2010graphesn,bui2025random}. A probe on a random encoder is such a reservoir: it measures what the image carries, as the pixel classifier does. Pretraining adds two capabilities: from one labeled example per family, a linear readout reaches $0.90$ on the pretrained features and about $0.70$ on a random encoder (\Cref{tab:fewctrl}), and the pretrained features read structure that the image does not draw as blocks (\Cref{app:propmatched}). One pixel permutation shared by all images keeps the accuracy, at $0.93$ to $0.97$ (\Cref{tab:probectrl}). The probe therefore uses where each value lies in the image, which a shared permutation keeps fixed across images, and does not need the two-dimensional neighborhoods of the pixels. A different permutation for each image, which mixes the grayscale and color panels and the white margins differently in each image, lowers it to $0.54$ to $0.79$ over the default and a random node order,
above random guessing, probably because each image keeps its color histogram. Probes trained on shuffled labels stay between
$0.12$ and $0.20$ in every condition.

\textbf{Random features and the few-shot readout.} We show that pretraining improves
the sample efficiency of the readout, while accessibility does not depend on it. We repeat the few-shot readout of
Section~\ref{sec:close} with SmolVLM2-2.2B, layer $12$, logistic regression and the same $50$ draws and $70$ test images, as detailed in Appendix~\ref{app:setup}. We run it with the vision encoder and connector re-initialized as defined by the model (two
seeds), with the whole model re-initialized, and on the raw pixels ($88\times22$ grayscale) without any model.
Table~\ref{tab:fewctrl} gives the result (random guessing $0.14$). The draws are shared across conditions, so the comparisons are paired.
The pretrained features exceed the random vision encoder on every draw with one and with two examples per family, by
about $0.20$ and $0.14$ on average, and exceed the pixels by $0.06$ with one example and not measurably from two
examples on. With the whole training pool, the random vision encoder costs little ($0.97$ and $0.99$ compared with $1.00$ at
the same layer), as for the Qwen3-VL-8B probe above.

\begin{table}[h]
\centering
\caption{Few-shot readout accuracy on the seven-way task by examples per family, with pretrained features, random features and raw pixels.}
\label{tab:fewctrl}
\small
\setlength{\tabcolsep}{3pt}
\begin{tabular}{lccccc}
\toprule
 & \multicolumn{3}{c}{All families} & \multicolumn{2}{c}{Relational} \\
\cmidrule(lr){2-4}\cmidrule(lr){5-6}
Features & $1$ & $2$ & $4$ & $1$ & $4$ \\
\midrule
Pretrained model & 0.90 & 0.94 & 0.98 & 0.69 & 0.93 \\
Random vision encoder, seed $1$ & 0.70 & 0.81 & 0.87 & 0.46 & 0.71 \\
Random vision encoder, seed $2$ & 0.68 & 0.80 & 0.89 & 0.43 & 0.79 \\
Whole model random & 0.72 & 0.81 & 0.88 & 0.50 & 0.72 \\
Raw pixels, no model & 0.84 & 0.94 & 0.98 & 0.62 & 0.93 \\
\bottomrule
\end{tabular}
\end{table}

\begin{table}[h]
\centering
\caption{Probe accuracy on the image-token features of Qwen3-VL-8B by language-model layer, default node order, with pretrained or re-initialized features and with original or permuted pixels. Random guessing scores $0.14$.}
\label{tab:probectrl}
\small
\setlength{\tabcolsep}{4pt}
\begin{tabular}{lccccc}
\toprule
Layer & $0$ & $9$ & $18$ & $27$ & $36$ \\
\midrule
Pretrained & 0.97 & 0.97 & 0.96 & 0.97 & 0.97 \\
Random vision encoder & 0.96 & 0.97 & 0.97 & 0.96 & 0.96 \\
Shared pixel permutation & 0.96 & 0.97 & 0.93 & 0.96 & 0.96 \\
Per-image pixel permutation & 0.71 & 0.79 & 0.59 & 0.67 & 0.56 \\
\bottomrule
\end{tabular}
\end{table}

\subsection{Global image statistics}
\label{app:imgstats}
We test whether the labels need spatial structure at all. We show that they do
not: statistics that carry no spatial arrangement read every label the probes read, at their accuracy or within $0.03$ of it,
including all $20$ relational queries of the seven-way task, as Table~\ref{tab:imgstats} shows. Specifically, on the same
images and splits as our probes and pixel classifier, we read the labels from the whole-image color histogram ($32$
bins per channel), the moments and quantiles of the pixel values of the whole image and of each panel, and the value
histograms of the adjacency panel and of the covariance panels, each read by a standardized logistic regression with
its regularization chosen by inner cross-validation. The two kinds of panel divide the work. On the seven-way task, the histogram of the adjacency
panel is less informative and the value distribution of the covariance panels carries the family, while on the property
tasks the darkness of the adjacency panel, essentially the edge count, reads all three targets and the histograms of the
covariance panels are near random guessing\ on bottleneck width and community count ($0.19$ and $0.36$) and read $0.53$ on density. Probes trained on shuffled labels average $0.12$ to $0.18$ on the seven-way task. The features change little with node order (their distance between two orders of one
graph is a small fraction of the distance between two graphs of a family). These statistics are still functions of
the graph, because the darkness of the adjacency panel is the edge density and a covariance histogram is a permutation-invariant
graph statistic. Our experiment therefore shows that the labels are available in these statistics.

\begin{table}[h]
\centering
\caption{Accuracy of linear classifiers of global image statistics, which carry no spatial structure, compared with the probe or
the pixel classifier on the same images and splits. The first two columns use the whole image, the third the adjacency panel and the fourth the covariance panels.\ The fifth column also uses the covariance panels. The probe range starts at layer $10$ for Llama-3.2-11B, whose layer $0$ holds a single image token.}
\label{tab:imgstats}
\small
\setlength{\tabcolsep}{4pt}
\begin{tabular}{lcccccl}
\toprule
Task (test images) & Histogram & Moments & $\mathbf A$ histogram & $\Kmat$ moments & $\Kmat$ histogram & Reference \\
\midrule
Qwen3-VL-8B queries ($70$) & $0.96$ & $1.00$ & $0.63$ & $1.00$ & $0.96$ & probe $0.96$--$0.97$ \\
Table~\ref{tab:zeroshot} queries ($70$) & $0.94$ & $0.97$ & $0.66$ & $0.97$ & $0.94$ & probes $0.96$--$1.00$ \\
Held-out renderings ($126$) & $0.96$ & $0.98$ & $0.62$ & $0.98$ & $0.95$ & probe $0.96$--$0.98$ \\
Density ($36$) & $0.97$ & $1.00$ & $1.00$ & $1.00$ & $0.53$ & pixel classifier $0.97$ \\
Bottleneck width ($36$) & $0.92$ & $1.00$ & $1.00$ & $0.72$ & $0.19$ & pixel classifier $0.83$ \\
Community count ($36$) & $0.86$ & $0.89$ & $0.92$ & $0.78$ & $0.36$ & pixel classifier $0.69$ \\
\bottomrule
\end{tabular}
\end{table}

\subsection{Handcrafted texture descriptors}
\label{app:descriptors}
We also read the labels from handcrafted texture descriptors, on the same images and splits as \Cref{tab:imgstats}:
histograms of oriented gradients (HOG), histograms of uniform local binary patterns (LBP), gray-level co-occurrence
statistics (GLCM) and the energies of a bank of Gabor filters, each computed for every panel and for the whole image and read,
alone and all four together, by a standardized logistic regression with its regularization chosen by inner cross-validation.
These descriptors read the seven families at $0.97$ to $1.00$ and the property targets at $0.64$ to $1.00$, as
\Cref{tab:descriptors} shows, in line with the global statistics of \Cref{tab:imgstats}. On the synthetic tasks, the labels are
therefore available in local image statistics, and \Cref{app:propmatched} shows that the descriptors also read both
topological targets when the number of edges is fixed.
\begin{table}[h]
\centering
\caption{Accuracy of linear classifiers of handcrafted texture descriptors on the images and splits of \Cref{tab:imgstats}, compared with the probe or the pixel classifier on the same images and splits.}
\label{tab:descriptors}
\small
\setlength{\tabcolsep}{4pt}
\begin{tabular}{lcccccl}
\toprule
Task (test images) & HOG & LBP & GLCM & Gabor & All four & Reference \\
\midrule
Qwen3-VL-8B queries ($70$) & $0.99$ & $0.97$ & $1.00$ & $1.00$ & $0.99$ & probe $0.96$--$0.97$ \\
Table~\ref{tab:zeroshot} queries ($70$) & $0.99$ & $0.97$ & $1.00$ & $0.99$ & $0.99$ & probes $0.96$--$1.00$ \\
Held-out renderings ($126$) & $0.98$ & $0.99$ & $0.99$ & $0.99$ & $0.99$ & probe $0.96$--$0.98$ \\
Density ($36$) & $0.89$ & $0.92$ & $0.97$ & $1.00$ & $0.92$ & pixel classifier $0.97$ \\
Bottleneck width ($36$) & $0.75$ & $0.97$ & $0.97$ & $1.00$ & $0.83$ & pixel classifier $0.83$ \\
Community count ($36$) & $0.64$ & $0.89$ & $0.86$ & $0.78$ & $0.75$ & pixel classifier $0.69$ \\
\bottomrule
\end{tabular}
\end{table}

\subsection{Ablation of the rendering for the pixel classifier}
\label{app:robust}
We show
that the pixel classifier reads the structure, not a property of our renderer. Table~\ref{tab:robust} collects three checks. As a graph-native reference on the same split, a three-layer GCN on the raw graphs with one-hot tags also classifies all $126$ held-out graphs correctly. Within each condition of the first block, the ResNet-18 pixel classifier
(or, for resolution, the convolutional one) is trained and tested on renderings made the same way
($40$ graphs per family, $30\%$ held out): it is unaffected by a random node order, a grayscale color map and inputs of
$96\times24$ pixels. In the second block, the ResNet-18 pixel classifier is trained on the default renderer and tested on the same
graphs drawn with other color maps, resolution and aspect ratio ($60$ graphs per family, $126$ test images), and its
accuracy stays close to that of the first block. In the
third block, the random projection is removed ($\R_0=\X$): neither the pixel classifiers ($420$ images, $126$ test) nor
GPT-5.5 on the $70$ frontier queries change, so the reporting gap does not come from the projection.

\begin{table}[h]
\centering
\caption{Pixel-classifier accuracy under changes of node order, color map, resolution and renderer, and without the random projection. Random guessing scores $0.14$.}
\label{tab:robust}
\small
\setlength{\tabcolsep}{4pt}
\begin{tabular}{llc}
\toprule
Check & Condition & Accuracy \\
\midrule
Node order (ResNet-18) & default / random permutation & 1.000 / 1.000 \\
Color map (ResNet-18) & viridis / grayscale & 1.000 / 1.000 \\
Input size (convolutional) & $96\times24$ / $192\times48$ / $384\times96$ pixels & 1.000 / 1.000 / 0.988 \\
\midrule
Renderer (ResNet-18) & trained on default, tested on magma, $150$ dpi, other aspect & 0.984 \\
\midrule
Projection (both pixel classifiers) & with / without & 1.000 / 1.000 \\
Projection (GPT-5.5, zero-shot) & with / without & 0.557 / 0.557 \\
\quad relational queries & with / without & 0/20 / 1/20 \\
\bottomrule
\end{tabular}
\end{table}

\section{Additional zero-shot results}
\label{app:zeroshotmore}

\subsection{Property questions}
\label{app:prop}
Table~\ref{tab:prop} gives the property questions of Section~\ref{sec:report} for every
model. The tasks are defined in Appendix~\ref{app:setup}. Because the pixel classifier is tested on $36$ of the $120$ images,
we also re-score the original answers of the seven VLMs on those same $36$ images. On them the VLMs reach $0.14$ to $0.39$
on bottleneck width and $0.17$ to $0.33$ on community count, compared with $0.83$ and $0.69$ for the pixel classifier, and $0.31$ to
$0.58$ on edge density, compared with $0.97$. The paired comparison therefore gives the same conclusion. Unparsed
answers count as wrong and are frequent for the Qwen3.5 models (up to $63$ of $120$ on bottleneck width), but
they do not explain the gap: among parsed answers alone, the VLMs reach $0.30$ to $0.50$ on bottleneck width and $0.29$
to $0.40$ on community count, as \Cref{tab:propparse} reports for each model. The pixel classifier is the reference for what the images carry.

The three prompts name the levels in words and do not state their boundaries, such as the edge counts of the density
tertiles or the numbers of bridges. Part of the error of a model can therefore be one of calibration, and one labeled
example per level in context lifts Gemma-4-31B from $0.33$ to $0.70$ on bottleneck width and from $0.33$ to $0.55$ on
community count ($117$ queries). In the images of \Cref{tab:prop}, the community graphs are in a random node order, and the diagonal blocks that the community prompt describes appear in the fixed-edge images of \Cref{app:propmatched}, whose nodes are in block order. The
prompts read, for edge density, bottleneck width and community count:

\begin{quote}\small\ttfamily
This image shows an adjacency matrix (greyscale) and node-covariance heatmaps K0-K3 of one graph. Denser graphs (more
edges) produce brighter, more filled covariance heatmaps. Judge this graph's number of edges. Reason briefly, then end
with one line exactly: answer=<few/medium/many>.
\end{quote}

\begin{quote}\small\ttfamily
This image shows an adjacency matrix and node-covariance heatmaps K0-K3 of a graph made of TWO clusters joined by some
bridging edges. More bridges make the two clusters mix more, brightening the off-diagonal (between-cluster) blocks of
the heatmaps. Judge how strongly the two clusters are connected. Reason briefly, then end with one line exactly:
answer=<weak/medium/strong>.
\end{quote}

\begin{quote}\small\ttfamily
This image shows an adjacency matrix and node-covariance heatmaps K0-K3 of a graph with community (block) structure.
Each community appears as a dense diagonal block in the covariance heatmaps. Count how many communities the graph has.
Reason briefly, then end with one line exactly: answer=<two/three/four>.
\end{quote}

With the same single labeled image per level, we also train \ours{} on the frozen features of layer $30$, the middle layer of Gemma-4-31B, a logistic regression as in \Cref{app:icl}, and test it on the same $117$ queries. It reaches $0.45$ on bottleneck width and $0.63$ on community count, where the in-context answers reach $0.70$ and $0.55$, as \Cref{tab:gemmasplit} shows.
\begin{table}[h]
\centering
\caption{Accuracy on the three-way property questions ($N=120$ each, random guessing $0.33$). The pixel classifier is tested on $36$ of the images.}
\label{tab:prop}
\small
\setlength{\tabcolsep}{2.4pt}
\begin{tabular}{lccc}
\toprule
& \multicolumn{3}{c}{Accuracy $\uparrow$} \\
\cmidrule(lr){2-4}
Model & Density & Bottleneck & Community \\
\midrule
Pixel classifier & 0.97 & 0.83 & 0.69 \\
\midrule
Qwen3.5-4B & 0.27 & 0.24 & 0.16 \\
Qwen3.5-9B & 0.37 & 0.14 & 0.31 \\
Qwen3.5-27B & 0.51 & 0.36 & 0.26 \\
Qwen3.5-122B-A10B & 0.53 & 0.33 & 0.34 \\
Gemma-4-E4B & 0.45 & 0.38 & 0.32 \\
Gemma-4-26B-A4B & 0.57 & 0.33 & 0.27 \\
Gemma-4-31B & 0.44 & 0.33 & 0.33 \\
\bottomrule
\end{tabular}
\end{table}

\begin{table}[h]
\centering
\caption{Unparsed answers (of $120$) and accuracy among the parsed answers on the property questions of \Cref{tab:prop}, where unparsed answers count as wrong.}
\label{tab:propparse}
\small
\setlength{\tabcolsep}{3pt}
\begin{tabular}{lcccccc}
\toprule
& \multicolumn{3}{c}{Unparsed answers} & \multicolumn{3}{c}{Accuracy among parsed answers} \\
\cmidrule(lr){2-4}\cmidrule(lr){5-7}
Model & Density & Bottleneck & Community & Density & Bottleneck & Community \\
\midrule
Qwen3.5-4B & 9 & 42 & 57 & 0.29 & 0.37 & 0.30 \\
Qwen3.5-9B & 7 & 63 & 14 & 0.39 & 0.30 & 0.35 \\
Qwen3.5-27B & 3 & 34 & 43 & 0.52 & 0.50 & 0.40 \\
Qwen3.5-122B-A10B & 0 & 0 & 15 & 0.53 & 0.33 & 0.39 \\
Gemma-4-E4B & 0 & 0 & 3 & 0.45 & 0.38 & 0.32 \\
Gemma-4-26B-A4B & 0 & 0 & 9 & 0.57 & 0.33 & 0.29 \\
Gemma-4-31B & 0 & 0 & 0 & 0.44 & 0.33 & 0.33 \\
\bottomrule
\end{tabular}
\end{table}

\textbf{Probes on the features of the answering models.} To measure the accessible stage on the same images, we probe
the features of two of the seven models whose weights are open, Qwen3.5-9B and Gemma-4-E4B, with the probe of
Section~\ref{sec:access}: mean-pooled image-token states of five language-model layers under the zero-shot prompt of
that model, and a logistic regression trained on the $84$ training images of the pixel classifier and tested on its $36$ test images.
Table~\ref{tab:propprobe} shows that, at every layer, the probe is at most $0.06$ below the pixel classifier and often above it, while the answers of the models on the same images are right on $0.19$ to $0.42$. At the last layer, the exact
McNemar test favors the probe on every task ($p\le0.0044$). Five-fold cross-validation over all $120$ images agrees,
and shuffled training labels give $0.29$ to $0.42$. Appendix~\ref{app:imgstats} shows that, as on the seven-way task, global image statistics also read these labels. The probes use
the current open weights, and the zero-shot answers come from the hosted models.

\begin{table}[h]
\centering
\caption{Property questions on the $36$ test images of the pixel classifier: the pixel classifier, the answers of each model, and a
probe on the features of that model over five layers and at the last layer.}
\label{tab:propprobe}
\small
\setlength{\tabcolsep}{3pt}
\begin{tabular}{llcccc}
\toprule
Model & Task & Pixel & Answers & Probe, layers & Probe, last \\
\midrule
Qwen3.5-9B & Density & 0.97 & 0.39 & 0.94--1.00 & 0.94 \\
 & Bottleneck & 0.83 & 0.19 & 0.83--0.94 & 0.92 \\
 & Community & 0.69 & 0.31 & 0.69--0.83 & 0.69 \\
\midrule
Gemma-4-E4B & Density & 0.97 & 0.42 & 0.92--0.97 & 0.94 \\
 & Bottleneck & 0.83 & 0.36 & 0.81--0.97 & 0.86 \\
 & Community & 0.69 & 0.31 & 0.67--0.86 & 0.67 \\
\bottomrule
\end{tabular}
\end{table}

\begin{table}[h]
\centering
\caption{Gemma-4-31B on the property questions of \Cref{tab:prop}: the zero-shot answer, the answer with one labeled image per level in its prompt, and \ours{} on the frozen features of its middle layer, trained on the same three images.}
\label{tab:gemmasplit}
\small
\setlength{\tabcolsep}{4pt}
\begin{tabular}{lcc}
\toprule
Gemma-4-31B & Bottleneck width $\uparrow$ & Community count $\uparrow$ \\
\midrule
Zero-shot answer ($120$ images) & 0.33 & 0.33 \\
One image per level, in context ($117$ queries) & 0.70 & 0.55 \\
One image per level, \ours{} ($117$ queries) & 0.45 & 0.63 \\
\bottomrule
\end{tabular}
\end{table}

\subsection{Property questions with a fixed number of edges}
\label{app:propmatched}
In the generators of \Cref{tab:prop}, the number of edges changes with the community count and with the bottleneck width,
and the community graphs are drawn under a random relabeling of the nodes. We therefore generate both tasks again with the
same number of edges in every graph and with the nodes in the order that the prompt describes. Community graphs have $36$
nodes in $2$, $3$ or $4$ equal blocks and $106$ edges each: the edges between blocks are $4\%$ of the pairs across blocks,
rounded and placed uniformly, and the remaining edges are placed uniformly within the blocks. Bottleneck graphs join two
connected $12$-node clusters by $1$, $3$ or $6$ distinct bridges and have $120$ edges each. Each task has $40$ graphs per
level, rendered as the images of \Cref{tab:prop} with the nodes ordered by block or by cluster, and every trained reader uses
the $84$ training and $36$ test images of the pixel classifier. The answers use the prompts and decoding of \Cref{tab:prop},
from one run of each model, and unparsed answers count as wrong.

With the number of edges fixed, the histogram of the adjacency panel decreases from $0.92$ and $1.00$ to $0.28$ and $0.25$,
below the $0.33$ of random guessing, while the moments of the covariance panels still read $0.61$ and $0.72$, the texture descriptors
of \Cref{app:descriptors} $1.00$ and $0.72$, and the pixel classifier $0.83$ and $0.75$, as \Cref{tab:propmatched} shows. The
images therefore carry both topological targets beyond the edge count. On bottleneck width, the answers of Qwen3.5-122B-A10B,
Gemma-4-26B-A4B and Gemma-4-31B are at $0.33$, the level of random guessing. On community count, Qwen3.5-122B-A10B
answers $0.56$, while Gemma-4-26B-A4B and Gemma-4-31B count the blocks at $0.75$ and $0.89$ once the blocks are
contiguous, as the prompt describes. Qwen3.5-4B, Qwen3.5-9B and Gemma-4-E4B, run on our GPUs with the prompts and decoding of
\Cref{tab:prop}, answer both questions at $0.25$ to $0.44$, while probes on the features of Qwen3-VL-8B, Qwen3.5-9B and
Gemma-4-E4B, as in \Cref{tab:propprobe}, read community count at $0.75$ to $0.97$ and bottleneck width at $0.58$ to $0.94$ at every
probed layer.
\begin{table}[h]
\centering
\caption{Accuracy on the $36$ test images of the property questions of \Cref{tab:prop} and of the same questions with a fixed number of edges, in the node order that the prompt describes (random guessing $0.33$). On the images of \Cref{tab:prop}, the answers are the original answers of that table; the fixed-edge answers marked ``our GPUs'' come from one run of the open weights, and the probe rows give the range over five layers (on the images of \Cref{tab:prop}, from \Cref{tab:propprobe}).}
\label{tab:propmatched}
\small
\setlength{\tabcolsep}{3.5pt}
\begin{tabular}{lcccc}
\toprule
& \multicolumn{2}{c}{Community count} & \multicolumn{2}{c}{Bottleneck width} \\
\cmidrule(lr){2-3}\cmidrule(lr){4-5}
Reader & Images of \Cref{tab:prop} & Fixed edge count & Images of \Cref{tab:prop} & Fixed edge count \\
\midrule
Color histogram of the image & 0.86 & 0.39 & 0.92 & 0.33 \\
Moments of the image & 0.89 & 0.53 & 1.00 & 0.44 \\
Histogram of the adjacency panel & 0.92 & 0.28 & 1.00 & 0.25 \\
Moments of the covariance panels & 0.78 & 0.61 & 0.72 & 0.72 \\
Texture descriptors, all four & 0.75 & 1.00 & 0.83 & 0.72 \\
Pixel classifier & 0.69 & 0.83 & 0.83 & 0.75 \\
\midrule
Qwen3.5-122B-A10B & 0.33 & 0.56 & 0.33 & 0.33 \\
Gemma-4-26B-A4B & 0.31 & 0.75 & 0.31 & 0.33 \\
Gemma-4-31B & 0.31 & 0.89 & 0.33 & 0.33 \\
Qwen3.5-4B, our GPUs & 0.17 & 0.36 & 0.14 & 0.28 \\
Qwen3.5-9B, our GPUs & 0.31 & 0.31 & 0.19 & 0.25 \\
Gemma-4-E4B, our GPUs & 0.31 & 0.44 & 0.36 & 0.36 \\
\midrule
Probe on Qwen3-VL-8B, five layers & -- & 0.75--0.97 & -- & 0.64--0.81 \\
Probe on Qwen3.5-9B, five layers & 0.69--0.83 & 0.86--0.92 & 0.83--0.94 & 0.58--0.78 \\
Probe on Gemma-4-E4B, five layers & 0.67--0.86 & 0.92--0.97 & 0.81--0.97 & 0.75--0.94 \\
\bottomrule
\end{tabular}
\end{table}

With the number of edges fixed, the block node order draws the communities and the bottleneck as blocks of the plotted matrices,
which the pixel classifier and a randomly initialized vision encoder read. In a random node order, which draws no block, the
pretrained features of Qwen3-VL-8B improve on the random encoder at each of the five layers on both targets, as
\Cref{tab:propmatchedrand} shows. Pretraining therefore improves the readout when the image draws no block.
\begin{table}[h]
\centering
\caption{Our probes on the fixed-edge sets of \Cref{tab:propmatched} in block and in random node order: accuracy on the $36$ test images (random guessing $0.33$), range over the five layers of Qwen3-VL-8B with the pretrained and with a randomly initialized vision encoder and connector, as in \Cref{tab:probectrl}.}
\label{tab:propmatchedrand}
\small
\setlength{\tabcolsep}{3.5pt}
\begin{tabular}{lcccc}
\toprule
& \multicolumn{2}{c}{Community count} & \multicolumn{2}{c}{Bottleneck width} \\
\cmidrule(lr){2-3}\cmidrule(lr){4-5}
Reader & Block order & Random order & Block order & Random order \\
\midrule
Pixel classifier & 0.83 & 0.39 & 0.75 & 0.58 \\
Random vision encoder, five layers & 0.72--1.00 & 0.31--0.39 & 0.53--0.83 & 0.39--0.50 \\
Pretrained Qwen3-VL-8B, five layers & 0.75--0.97 & 0.44--0.61 & 0.64--0.81 & 0.58--0.72 \\
\bottomrule
\end{tabular}
\end{table}

\subsection{Prompt and in-context interventions}
\label{app:prompts}
Every prompt or in-context intervention keeps Nemotron-Nano-12B-VL within $0.03$ of random guessing. Table~\ref{tab:prompts} holds the model
and the $70$ images fixed and varies how the task is posed. The in-context row gives the model one
composite image with seven labeled reference thumbnails (Type~A--G) above the query, and the model answers
``cycle'' for $69$ of the $70$ queries. The last row is the pixel classifier on the same $70$ query images.

\begin{table}[h]
\centering
\caption{Accuracy of Nemotron-Nano-12B-VL for each way of posing the task ($N=70$, random guessing $0.143$), and the pixel classifier on the same images.}
\label{tab:prompts}
\small
\begin{tabular}{llc}
\toprule
Intervention & Type & Accuracy \\
\midrule
Observe, then classify with a per-family rubric & prompt & 0.171 \\
Neutral labels Type~A--G & prompt & 0.143 \\
Seven labeled reference thumbnails in one image & in-context & 0.143 \\

\midrule

Pixel classifier, the same $70$ query images & supervised & 0.971 \\
\bottomrule
\end{tabular}
\end{table}

\subsection{In-context examples and the readout with the same labels}
\label{app:icl}
We give Qwen3-VL-8B $k$ labeled images per class in its prompt and train \ours{} on its frozen features with the same images.
The prompt follows the one-shot run of the paper: each labeled image is followed by its label, then come the query image and the
question of the task. \ours{} is the readout of Section~\ref{sec:close}, a logistic regression on the mean-pooled image-token
states of one layer. For $k$ below the whole training pool, both use the same three nested draws of the labeled images, and we
report the mean; the whole pool, $30$ images per family on the seven-way task and $28$ per level on the property tasks of
\Cref{tab:prop}, is used once. Decoding is greedy, every answer of Qwen3-VL-8B is parsed, and an unparsed answer counts as wrong. In context, the seven-way accuracy reaches $0.84$
with $8$ and with $30$ images per family, with $104{,}044$ prompt tokens per query at the whole pool, while
\ours{} reaches $0.86$ to $0.88$ from one image per family at every layer. As \Cref{tab:icl} shows, \ours{} on the middle layer is
above the in-context answers at every $k$ on all four tasks. With the same draws, prompts and decoding, \ours{} on the middle
layer of Gemma-4-E4B is also above its in-context answers at every $k$ on all four tasks, with at most $7$ unparsed
answers in a setting, as \Cref{tab:iclgemma} shows. We run Qwen3.5-9B with its thinking mode off: with it on, $2{,}946$ of its
$3{,}026$ answers, over the zero-shot pass and every number of labeled images, reach the budget of $1{,}024$ new tokens before they end. With the same draws and prompts, \ours{} on its
middle layer is above its in-context answers at every $k$ on all four tasks, and every answer with labeled images in the prompt
is parsed (\Cref{tab:iclgemma}).
\begin{table}[h]
\centering
\caption{Our comparison of in-context examples and \ours{} with the same labeled images on Qwen3-VL-8B: accuracy of the answers with $k$ labeled images per class in the prompt, and of \ours{} on the frozen features of each layer (mean over three draws of the labeled images; the whole pool once). Random guessing is $0.14$ on the seven-way task and $0.33$ on the property tasks. On the seven-way task, the whole pool is the probe of \Cref{tab:probectrl}.}
\label{tab:icl}
\small
\setlength{\tabcolsep}{4pt}
\begin{tabular}{lcccccc}
\toprule
$k$ per class & $1$ & $2$ & $4$ & $8$ & $16$ & all \\
\midrule
\multicolumn{7}{l}{\textit{Seven-way ($70$ query images)}} \\
In context & 0.55 & 0.54 & 0.67 & 0.84 & 0.74 & 0.84 \\
\ours{}, layer $0$ & 0.87 & 0.90 & 0.91 & 0.97 & 0.97 & 0.97 \\
\ours{}, layer $9$ & 0.88 & 0.93 & 0.94 & 0.97 & 0.97 & 0.97 \\
\ours{}, layer $18$ (middle) & 0.87 & 0.91 & 0.93 & 0.97 & 0.97 & 0.96 \\
\ours{}, layer $27$ & 0.87 & 0.90 & 0.94 & 0.97 & 0.97 & 0.97 \\
\ours{}, layer $36$ & 0.86 & 0.91 & 0.95 & 0.97 & 0.97 & 0.97 \\
\midrule
\multicolumn{7}{l}{\textit{Density ($36$ test images)}} \\
In context & 0.31 & 0.39 & 0.41 & 0.43 & 0.55 & 0.42 \\
\ours{}, layer $0$ & 0.60 & 0.74 & 0.80 & 0.87 & 0.93 & 1.00 \\
\ours{}, layer $9$ & 0.64 & 0.76 & 0.80 & 0.95 & 0.98 & 1.00 \\
\ours{}, layer $18$ (middle) & 0.61 & 0.78 & 0.85 & 0.90 & 0.97 & 1.00 \\
\ours{}, layer $27$ & 0.64 & 0.75 & 0.83 & 0.87 & 0.88 & 0.97 \\
\ours{}, layer $36$ & 0.63 & 0.69 & 0.77 & 0.84 & 0.91 & 0.94 \\
\midrule
\multicolumn{7}{l}{\textit{Bottleneck width ($36$)}} \\
In context & 0.50 & 0.56 & 0.49 & 0.55 & 0.56 & 0.75 \\
\ours{}, layer $0$ & 0.42 & 0.46 & 0.47 & 0.58 & 0.74 & 0.78 \\
\ours{}, layer $9$ & 0.51 & 0.59 & 0.65 & 0.69 & 0.86 & 0.92 \\
\ours{}, layer $18$ (middle) & 0.53 & 0.60 & 0.70 & 0.78 & 0.83 & 0.86 \\
\ours{}, layer $27$ & 0.45 & 0.56 & 0.58 & 0.65 & 0.74 & 0.83 \\
\ours{}, layer $36$ & 0.43 & 0.47 & 0.56 & 0.58 & 0.71 & 0.75 \\
\midrule
\multicolumn{7}{l}{\textit{Community count ($36$)}} \\
In context & 0.31 & 0.38 & 0.37 & 0.36 & 0.33 & 0.44 \\
\ours{}, layer $0$ & 0.47 & 0.50 & 0.56 & 0.58 & 0.64 & 0.67 \\
\ours{}, layer $9$ & 0.54 & 0.56 & 0.65 & 0.65 & 0.67 & 0.69 \\
\ours{}, layer $18$ (middle) & 0.53 & 0.58 & 0.70 & 0.65 & 0.64 & 0.64 \\
\ours{}, layer $27$ & 0.52 & 0.56 & 0.59 & 0.63 & 0.61 & 0.61 \\
\ours{}, layer $36$ & 0.46 & 0.56 & 0.58 & 0.56 & 0.57 & 0.56 \\
\bottomrule
\end{tabular}
\end{table}

\begin{table}[h]
\centering
\caption{Our comparison of in-context examples and \ours{} with the same labeled images on Gemma-4-E4B and Qwen3.5-9B, as in \Cref{tab:icl}: accuracy of the answers with $k$ labeled images per class in the prompt, and of \ours{} on the frozen features of the middle layer of each model (mean over three draws of the labeled images; the whole pool once). On the property tasks, the whole pool is the probe of \Cref{tab:propprobe}.}
\label{tab:iclgemma}
\small
\setlength{\tabcolsep}{4pt}
\begin{tabular}{lcccccc}
\toprule
$k$ per class & $1$ & $2$ & $4$ & $8$ & $16$ & all \\
\midrule
\multicolumn{7}{l}{\textit{Seven-way ($70$ query images)}} \\
Gemma-4-E4B, in context & 0.34 & 0.34 & 0.43 & 0.43 & 0.55 & 0.39 \\
Gemma-4-E4B, \ours{}, layer $21$ & 0.82 & 0.93 & 0.97 & 0.97 & 0.97 & 0.97 \\
Qwen3.5-9B, in context & 0.44 & 0.42 & 0.46 & 0.42 & 0.46 & 0.43 \\
Qwen3.5-9B, \ours{}, layer $16$ & 0.90 & 0.95 & 0.95 & 0.97 & 0.99 & 0.97 \\
\midrule
\multicolumn{7}{l}{\textit{Density ($36$ test images)}} \\
Gemma-4-E4B, in context & 0.56 & 0.68 & 0.69 & 0.68 & 0.38 & 0.47 \\
Gemma-4-E4B, \ours{}, layer $21$ & 0.76 & 0.89 & 0.90 & 0.92 & 0.93 & 0.97 \\
Qwen3.5-9B, in context & 0.65 & 0.56 & 0.57 & 0.69 & 0.54 & 0.44 \\
Qwen3.5-9B, \ours{}, layer $16$ & 0.68 & 0.81 & 0.82 & 0.93 & 0.95 & 1.00 \\
\midrule
\multicolumn{7}{l}{\textit{Bottleneck width ($36$)}} \\
Gemma-4-E4B, in context & 0.36 & 0.35 & 0.41 & 0.37 & 0.33 & 0.36 \\
Gemma-4-E4B, \ours{}, layer $21$ & 0.58 & 0.63 & 0.69 & 0.74 & 0.78 & 0.81 \\
Qwen3.5-9B, in context & 0.48 & 0.56 & 0.49 & 0.49 & 0.52 & 0.56 \\
Qwen3.5-9B, \ours{}, layer $16$ & 0.56 & 0.59 & 0.61 & 0.68 & 0.81 & 0.94 \\
\midrule
\multicolumn{7}{l}{\textit{Community count ($36$)}} \\
Gemma-4-E4B, in context & 0.31 & 0.34 & 0.32 & 0.25 & 0.35 & 0.25 \\
Gemma-4-E4B, \ours{}, layer $21$ & 0.48 & 0.63 & 0.64 & 0.65 & 0.67 & 0.67 \\
Qwen3.5-9B, in context & 0.29 & 0.31 & 0.38 & 0.34 & 0.31 & 0.44 \\
Qwen3.5-9B, \ours{}, layer $16$ & 0.59 & 0.69 & 0.73 & 0.74 & 0.84 & 0.83 \\
\bottomrule
\end{tabular}
\end{table}

With the same draws, prompts and decoding, \ours{} on the middle layer of Gemma-4-31B, the model of the one-shot calibration of \Cref{app:prop}, is above its in-context answers at every $k$ on the seven-way task and on community count, and on density from $k=2$, as \Cref{tab:iclgemma31} shows. On bottleneck width, its in-context answers reach $0.77$ to $0.89$, and \ours{} reaches $0.81$ from $k=16$ on. These results show where in-context calibration improves reporting and where fitting a readout improves accuracy with the same labels, and the comparison depends on the model, the task and the number of labeled examples. Every answer of Gemma-4-31B is parsed. These values differ from those of \Cref{tab:gemmasplit}, where the in-context answers are the archived answers of the hosted model and both methods are tested on $117$ queries with one draw of the labeled images.
\begin{table}[h]
\centering
\caption{Our comparison of in-context examples and \ours{} with the same labeled images on Gemma-4-31B, as in \Cref{tab:icl}: accuracy of the answers with $k$ labeled images per class in the prompt, and of \ours{} on the frozen features of its middle layer (mean over three draws of the labeled images; the whole pool once).}
\label{tab:iclgemma31}
\small
\setlength{\tabcolsep}{4pt}
\begin{tabular}{lcccccc}
\toprule
$k$ per class & $1$ & $2$ & $4$ & $8$ & $16$ & all \\
\midrule
\multicolumn{7}{l}{\textit{Seven-way ($70$ query images)}} \\
In context & 0.85 & 0.84 & 0.85 & 0.86 & 0.86 & 0.84 \\
\ours{}, layer $30$ (middle) & 0.90 & 0.94 & 0.94 & 0.99 & 0.99 & 0.99 \\
\midrule
\multicolumn{7}{l}{\textit{Density ($36$ test images)}} \\
In context & 0.77 & 0.79 & 0.80 & 0.77 & 0.71 & 0.89 \\
\ours{}, layer $30$ (middle) & 0.74 & 0.87 & 0.90 & 0.85 & 0.91 & 0.92 \\
\midrule
\multicolumn{7}{l}{\textit{Bottleneck width ($36$)}} \\
In context & 0.81 & 0.80 & 0.89 & 0.84 & 0.77 & 0.83 \\
\ours{}, layer $30$ (middle) & 0.51 & 0.57 & 0.70 & 0.73 & 0.81 & 0.81 \\
\midrule
\multicolumn{7}{l}{\textit{Community count ($36$)}} \\
In context & 0.56 & 0.46 & 0.56 & 0.55 & 0.64 & 0.72 \\
\ours{}, layer $30$ (middle) & 0.64 & 0.74 & 0.71 & 0.72 & 0.78 & 0.78 \\
\bottomrule
\end{tabular}
\end{table}

\subsection{Decoding noise}
\label{app:decoding}
Each zero-shot query in the paper is answered once, so its intervals cover the sampling of queries but not decoding. We rerun Qwen3-VL-8B on the $70$ default-order query images with both prompts: greedy
decoding reproduces the original answers text for text, and we then sample ten answers per image at temperatures $0.7$
and $1.0$ with the nucleus and top-$k$ settings of the model and fixed seeds. Table~\ref{tab:decoding} shows that the answers to the structured prompt do not depend on decoding: ``community'' takes $672$ of $700$ answers at temperature $0.7$
and no sample answers a relational query correctly. With the short prompt, decoding moves the accuracy by about
$0.05$ between sets of samples, and a majority vote over ten samples reaches $0.47$, but the improvement is on trees, random
graphs and cycles: heterophilic graphs are answered correctly in $1$ of $200$ samples and bottleneck graphs in none.

\begin{table}[h]
\centering
\caption{Qwen3-VL-8B on the $70$ query images under repeated sampling: accuracy (mean and standard deviation over ten
sets of samples) and correct relational answers of $20$.}
\label{tab:decoding}
\small
\setlength{\tabcolsep}{4pt}
\begin{tabular}{llcc}
\toprule
Prompt & Decoding & Accuracy & Relational \\
\midrule
Structured & greedy & $0.143$ & $0$ \\
 & $T=0.7$ & $0.143\pm0.000$ & $0$ \\
 & $T=1.0$ & $0.144\pm0.005$ & $0$ \\
\midrule
Short & greedy & $0.371$ & $9$ \\
 & $T=0.7$ & $0.367\pm0.046$ & $7.3$ \\
 & $T=1.0$ & $0.334\pm0.044$ & $7.3$ \\
\bottomrule
\end{tabular}
\end{table}

\subsection{The pattern of zero-shot errors}
\label{app:confusion}
The generator names of the seven-way task are not mutually exclusive in meaning: a bottleneck graph and a homophilic
graph both contain dense blocks, so ``community'' is a near answer for them. This overlap motivates the property
questions of Section~\ref{sec:report}. Table~\ref{tab:confusion} separates these errors from the others for the eleven models whose per-query answers
were recorded (GPT-4o and GPT-4.1 answered ``community'' on all twenty relational queries). Of the $514$ errors,
$344$ are the answer ``community'' and $169$ of these are the near errors above. The rest are not explained by
overlapping names: $108$ errors call a tree, a cycle or a random graph a community. In addition, the bottleneck family
can be named: Llama-4-Maverick identifies all ten bottleneck graphs and Mistral-Medium seven, while four other
models answer ``community'' for every one of them. Our breakdown therefore shows that the answers collapse onto one familiar label more than
they confuse neighboring ones. A collapsed answer cannot be repaired by renaming: when a model gives its most frequent answer to $m$ of the $70$ queries, any fixed renaming of its answers is right on at most $10+70-m$ of them, because the $m$ identical answers are renamed to one family of ten queries, and the last column of \Cref{tab:confusion} gives this bound. For Nemotron-Nano-VL-8B and Gemma-4-31B, the accuracy equals the bound. For Gemma-4-31B, the accuracy of $0.50$ and the share of $0.64$ correspond to $35$ correct answers and $45$ answers ``community'', of which at most $10$ are right: all $35$ of its errors are the answer ``community''.

\begin{table}[h]
\centering
\caption{Zero-shot errors per model: the most frequent answer and its share of the $70$ answers, how often the bottleneck, homophilic and heterophilic queries (ten each) are answered ``community'', and the highest accuracy that any fixed renaming of the answers can reach.}
\label{tab:confusion}
\small
\setlength{\tabcolsep}{3.5pt}
\begin{tabular}{lccccccc}
\toprule
 & & & \multicolumn{1}{c}{Bottleneck} & \multicolumn{3}{c}{Answered ``community''} & \\
\cmidrule(lr){4-4}\cmidrule(lr){5-7}
Model & Accuracy & Most frequent answer & correct & bottleneck & homophilic & heterophilic & Renaming bound \\
\midrule
Llama-3.2-90B & 0.13 & community (0.87) & 0 & 9 & 9 & 9 & 0.27 \\
Nemotron-Nano-VL-8B & 0.14 & community (1.00) & 0 & 10 & 10 & 10 & 0.14 \\
Nemotron-Nano-12B-VL & 0.17 & community (0.89) & 0 & 10 & 10 & 10 & 0.26 \\
Llama-3.2-11B & 0.19 & random (0.44) & 0 & 4 & 7 & 5 & 0.70 \\
Nemotron-omni-30B & 0.20 & random (0.33) & 1 & 7 & 8 & 1 & 0.81 \\
GPT-4o-mini & 0.33 & community (0.60) & 0 & 9 & 10 & 1 & 0.54 \\
Mistral-Medium & 0.34 & tree (0.40) & 7 & 3 & 7 & 6 & 0.74 \\
Llama-4-Maverick & 0.64 & community (0.36) & 10 & 0 & 10 & 3 & 0.79 \\
Kimi-K3 & 0.46 & heterophilic (0.49) & 0 & 1 & 5 & 2 & 0.66 \\
Gemma-4-31B & 0.50 & community (0.64) & 0 & 10 & 10 & 10 & 0.50 \\
GPT-5.5 & 0.56 & community (0.57) & 0 & 10 & 10 & 10 & 0.57 \\
\bottomrule
\end{tabular}
\end{table}

\subsection{Model size}
\label{app:scaling}
\begin{figure}[h]
\centering
\includegraphics[width=0.85\textwidth]{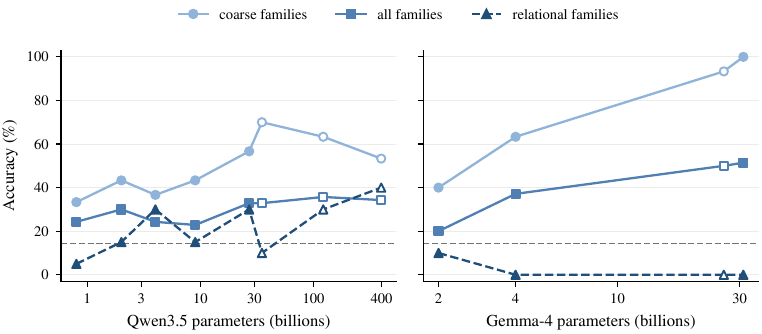}
\caption{Zero-shot accuracy on the seven-way task by model size, for the Qwen3.5 and Gemma-4 families. Accuracy on the coarse graph families tends to improve with size, while the relational graph families stay at or below $8$ of $20$ correct answers. Open markers are mixture-of-experts models, placed at their total size, and the dashed line marks random guessing.}
\label{fig:scaling}
\end{figure}

Figure~\ref{fig:scaling} plots the
Qwen3.5 and Gemma-4 families on the seven-way task with the short prompt and neutral image names. The
coarse families are community, random and cycle ($30$ queries), and the relational families homophilic and
heterophilic ($20$ queries). For Qwen3.5, coarse accuracy peaks at $0.70$ with the 35B mixture-of-experts model and
falls for the larger ones, while relational accuracy reaches its maximum of $8$ of $20$ only at 397B. For Gemma-4,
coarse accuracy reaches $1.00$ at 31B while relational accuracy falls to $0$ of $20$ from 4B onward. In both families, overall accuracy
stays at or below $0.51$.

\subsection{Rendering and reasoning effort for a frontier model}
\label{app:effort}
GPT-5.5 answers the seven-way task on the same $70$ graphs, with
neutral labels Type~A--G, under two renderings (the covariance map and a node--link drawing with a Kamada--Kawai
layout) and two reasoning-effort settings. Table~\ref{tab:effort} reports that both levers help: maximum effort raises the
covariance-map score from $0.20$ to $0.50$, and the node--link drawing raises it further, to $0.76$. These runs use the
neutral labels in place of the family names of the short prompt, with which GPT-5.5 scores $0.56$ in
Table~\ref{tab:zeroshot}, close to its score at maximum effort here. A literal drawing
is therefore easier to name zero-shot than a matrix rendering, and our zero-shot conclusions concern matrix renderings
of the kind used in graph learning. Nonetheless, the best cell stays below the pixel classifier of the covariance map, which reaches $0.94$ to $0.99$ on the zero-shot query sets in Appendix~\ref{app:paired}.

\begin{table}[h]
\centering
\caption{GPT-5.5 accuracy by reasoning effort and rendering on $70$ graphs with neutral labels. Random guessing scores $0.14$.}
\label{tab:effort}
\small
\begin{tabular}{lcc}
\toprule
Reasoning effort & Covariance map & Node--link drawing \\
\midrule
Low (default) & 0.200 & 0.357 \\
Maximum & 0.500 & 0.757 \\
\bottomrule
\end{tabular}
\end{table}

\subsection{Activation patching}
\label{app:steer}
On Qwen3-VL-8B with the short prompt and the $70$ query images of
Section~\ref{sec:report}, whose unpatched answers are identical to those of that section, we run a target image with the
hidden states at all $484$ image-token positions replaced, at the input of one decoder block, by those of a source
image whose answer differs ($210$ pairs, three sources per target), and decode greedily. Table~\ref{tab:patch} gives
the result together with two reference patches on the same targets, which separate an effect of the source image from any disturbance of the states: norm-matched noise at the same positions, and a source with the
same answer. At blocks $9$ and $18$, patching changes the answer more often than noise does, also when each of the $70$ targets is counted once (\Cref{tab:patchref}), so these states drive the answer. At block $9$, the answer also moves to that of the source more often than under noise (exact McNemar $p=3.5\times10^{-13}$ over the targets). Where the answer on the source image is wrong ($108$ pairs), the
patched answer follows that wrong answer more often than the family of the source. From block $27$ on, patching the
image positions changes the answer no more than noise does. As a check, patching at the input of the first block reproduces the run of the source image.
We therefore show that the states from which a linear probe reads the family at every layer, as Section~\ref{sec:access} shows, drive the
answer, but that the model turns them into its own answer for the image, not into the family. The patched answer
does not drift toward the most frequent answer of the model, ``homophilic'': at block $9$, in the $150$ pairs whose
source answer is another label, it follows the source answer in $106$ of them ($0.71$),
and it becomes ``homophilic'' when neither image was answered so in four of them.  Each target appears in three pairs, and the pairs are therefore not independent samples. Over the $70$ targets, a target follows the source when at least two of its three patched answers equal the answer on the source image. The answer follows the source more often than under noise at block $9$ ($0.83$ compared with $0.17$, exact McNemar $p=3.5\times10^{-13}$), and at block $18$ ($0.43$ compared with $0.31$, $p=0.12$; a sign test on the per-target rates gives $p=2.2\times10^{-4}$). The Noise column of \Cref{tab:patch} is the fraction of pairs in which the noise-patched answer equals the answer on the source image, and \Cref{tab:patchref} adds how often each reference patch changes the answer. At the level of the $70$ targets, where a target counts as changed when at least two of its three pairs change, patching with the source image changes the answer more often than noise at blocks $9$ and $18$ (exact McNemar test, $p=1.3\times10^{-7}$ and $p=1.1\times10^{-7}$). From block $27$ on, it changes the answer no more often than noise, and at block $35$ less often ($p=7.3\times10^{-4}$).

\begin{table}[h]
\centering
\caption{Activation patching on Qwen3-VL-8B with the short prompt: how often the patched answer changes, follows the
answer of the source, or, when that answer is wrong, follows it or the family of the source, with norm-matched
noise as the reference.\ The Noise column is the fraction of pairs in which the noise-patched answer equals the answer on the source image.}
\label{tab:patch}
\small
\setlength{\tabcolsep}{3pt}
\begin{tabular}{lccccc}
\toprule
 & \multicolumn{3}{c}{All pairs ($210$)} & \multicolumn{2}{c}{Source wrong ($108$)} \\
\cmidrule(lr){2-4}\cmidrule(lr){5-6}
Block & Change & Source answer & Noise & Source answer & Family \\
\midrule
$9$ & 0.86 & 0.74 & 0.17 & 0.62 & 0.17 \\
$18$ & 0.74 & 0.45 & 0.26 & 0.56 & 0.16 \\
$27$ & 0.31 & 0.07 & 0.14 & 0.12 & 0.05 \\
$35$ & 0.14 & 0.07 & 0.11 & 0.14 & 0.09 \\
\bottomrule
\end{tabular}
\end{table}

\begin{table}[h]
\centering
\caption{Reference patches for \Cref{tab:patch}: how often the answer changes when the image positions are patched with the source image, with norm-matched noise, or with a source whose answer equals that of the target, over the $210$ pairs and over the $70$ targets, with the exact McNemar test of the source patch compared with noise over the targets. Noise is applied once per target, and its rate over the pairs counts each target for its three pairs.}
\label{tab:patchref}
\small
\setlength{\tabcolsep}{3pt}
\begin{tabular}{lcccccc}
\toprule
& \multicolumn{3}{c}{Change, pairs ($210$)} & \multicolumn{3}{c}{Change, targets ($70$)} \\
\cmidrule(lr){2-4}\cmidrule(lr){5-7}
Block & Source & Noise & Same answer & Source & Noise & McNemar $p$ \\
\midrule
$9$ & 0.86 & 0.54 & 0.23 & 0.96 & 0.54 & $1.3\times10^{-7}$ \\
$18$ & 0.74 & 0.41 & 0.31 & 0.80 & 0.41 & $1.1\times10^{-7}$ \\
$27$ & 0.31 & 0.34 & 0.21 & 0.29 & 0.34 & $0.52$ \\
$35$ & 0.14 & 0.34 & 0.11 & 0.13 & 0.34 & $7.3\times10^{-4}$ \\
\bottomrule
\end{tabular}
\end{table}

\section{Ablation of the trained parameters}
\label{app:crossmodel}
Across sixteen models from six families, adapting the vision encoder raises the accuracy of every model, to
$0.85$ or more for all but four, as Table~\ref{tab:crossmodel} reports. The table extends the comparison of trained parameters of Table~\ref{tab:lora} to these models, on the synthetic property tasks in distribution, with means over five tasks
and three seeds. A head on frozen features reaches between $0.55$ and $0.75$, depending on the model. Of the other
four, the two Gemma-3 models reach $0.90$ and $0.88$ with all-module adapters, Qwen2.5-VL-32B reaches $0.83$ and
LLaVA-1.5 reaches $0.73$. The recolored column tests the vision adapter on
renderings with a different color map. Each mean is over the sixteen models. All runs follow the same fixed schedule and report the
final epoch.

\begin{table}[h]
\centering
\caption{SmolVLM2-2.2B accuracy on five property tasks by the adapted part of the model (low-rank adapters, or full fine-tuning), on the default renderings, on recolored renderings and on larger graphs. The probe reads the frozen middle layer with a logistic regression, and the other rows train a linear head on the last layer. The highest value in each column is in \textbf{bold}, the second highest \underline{underlined}.}
\label{tab:lora}
\small
\setlength{\tabcolsep}{4pt}
\begin{tabular}{lccc}
\toprule
Adapted part & Default & Recolored & Larger graphs \\
\midrule
None (probe) & 0.79 & 0.56 & 0.72 \\
Head only & 0.61 & 0.50 & 0.52 \\
Language model & 0.78 & 0.49 & 0.74 \\
Connector & 0.77 & 0.51 & 0.73 \\
Vision encoder & \textbf{0.89} & \underline{0.79} & \underline{0.76} \\
All modules & \textbf{0.89} & \textbf{0.81} & \underline{0.76} \\
Full fine-tuning & \underline{0.88} & 0.59 & \textbf{0.78} \\
\bottomrule
\end{tabular}
\end{table}

On SmolVLM2-2.2B, the vision and all-module adapters recover the synthetic tasks and keep most of their accuracy on
recolored renderings ($0.79$ and $0.81$) and on larger graphs ($0.76$), as Table~\ref{tab:lora} shows. The table gives every configuration for this model, in distribution and under two shifts, with means over five property tasks and three seeds (random guessing $0.33$). For SmolVLM2-2.2B, our experiments therefore show that the adaptation transfers to recolored renderings and to larger graphs.

\begin{table}[h]
\centering
\caption{Accuracy by trained parameters across sixteen models, in distribution and, for the vision adapters, on recolored renderings.}
\label{tab:crossmodel}
\small
\setlength{\tabcolsep}{4pt}
\begin{tabular}{lcccc}
\toprule
Model & Head only & Vision adapters & Vision, recolored & All modules \\
\midrule
SmolVLM2-256M & 0.65 & 0.90 & 0.83 & 0.91 \\
SmolVLM2-500M & 0.67 & 0.90 & 0.83 & 0.89 \\
SmolVLM2-2.2B & 0.61 & 0.89 & 0.79 & 0.89 \\
Qwen2-VL-2B & 0.65 & 0.88 & 0.65 & 0.89 \\
Qwen2.5-VL-3B & 0.64 & 0.86 & 0.65 & 0.87 \\
Gemma-3-4B & 0.61 & 0.75 & 0.68 & 0.90 \\
LLaVA-1.5-7B & 0.55 & 0.75 & 0.56 & 0.73 \\
LLaVA-1.6-7B & 0.73 & 0.91 & 0.87 & 0.90 \\
Idefics2-8B & 0.75 & 0.90 & 0.85 & 0.90 \\
Idefics3-8B & 0.63 & 0.90 & 0.80 & 0.87 \\
InternVL3-8B & 0.66 & 0.89 & 0.85 & 0.90 \\
Qwen2-VL-7B & 0.67 & 0.88 & 0.65 & 0.88 \\
Qwen2.5-VL-7B & 0.70 & 0.86 & 0.69 & 0.88 \\
Gemma-3-12B & 0.60 & 0.69 & 0.64 & 0.88 \\
Qwen2.5-VL-32B & 0.67 & 0.83 & 0.62 & 0.83 \\
Qwen2.5-VL-72B & 0.72 & 0.87 & 0.68 & 0.84 \\
\midrule
Mean & 0.66 & 0.85 & 0.73 & 0.87 \\
\bottomrule
\end{tabular}
\end{table}

\section{\oursbf{} on graph benchmarks: baselines and ablations}
\label{app:benchmarks}

\subsection{Tuned GNN baselines on the ECHO tasks}
\label{app:tuned}
Tuning brings the best GNN close to \ours{} on both ECHO tasks, as Table~\ref{tab:tuned} shows. The GNN panel keeps the configuration of each
benchmark, including a dropout of $0.2$ per layer and $0.5$ in the head. To measure how far tuning moves the GNN,
we tune five architectures on the same data and protocol. GatedGCN \citep{bresson2017gatedgcn}, GIN \citep{xu2019gin}
and GCNII \citep{chen2020gcnii} are tuned over width $\{128,256\}$, depth $\{6,10,16\}$, learning rate $\{10^{-3},5\cdot10^{-4}\}$
and dropout $\{0,0.1\}$. GPS \citep{rampasek2022gps} is tuned over depth $\{5,8\}$ and the same other values, and A-DGN
\citep{gravina2023adgn}, in the implementation released with the ECHO benchmark, is tuned with its two aggregations in place of dropout. The
grids of GatedGCN, GIN, GCNII and GPS also contain the configuration of the panel ($232$ configurations in total, $116$ per task, one seed each). For each architecture
the configuration with the lowest validation error is retrained with three seeds, and the tuned value is the
architecture with the lowest mean validation error. Each task therefore has $131$ runs, the $116$ configurations and the $15$ retrainings. This architecture is GPS on both tasks, and GPS also has the lowest test error, and the
choice therefore does not depend on the rule. Training uses the random-walk encodings, loss, optimizer, schedule, batch
size, epochs and patience of the panel. ECHO-energy uses the $12{,}000$ training and $2{,}500$ test graphs of \ours{} (with identical
targets), and ECHO-diameter the full official split. Relative to the configuration of the panel, removing the
dropout alone halves the ECHO-energy error of GatedGCN.

\textbf{Seed-level comparison with the tuned GPS.} On the ECHO columns of Table~\ref{tab:native}, we compare the three training seeds of \ours{} and of the tuned GPS with an exact one-sided
permutation test. On ECHO-diameter, every seed of \ours{} has a lower error
than every seed of the tuned GPS, and the test gives $p=0.05$, the smallest value that three seeds per method
allow. On ECHO-energy, the lower mean error of \ours{} lies within the spread of the GPS seeds, with $p=0.20$.

\begin{table}[h]
\centering
\caption{Test MAE ($\downarrow$, mean and standard deviation over three seeds) of the GNNs tuned on validation for the
ECHO tasks, compared with the panel and \ours{}.}
\label{tab:tuned}
\small
\setlength{\tabcolsep}{4pt}
\begin{tabular}{lcc}
\toprule
Model & ECHO-energy & ECHO-diameter \\
\midrule
GPS (tuned) & $0.0090\pm0.0018$ & $0.0148\pm0.0003$ \\
A-DGN (tuned) & $0.0167\pm0.0044$ & $0.0298\pm0.0011$ \\
GatedGCN (tuned) & $0.0210\pm0.0003$ & $0.0163\pm0.0027$ \\
GIN (tuned) & $0.0254\pm0.0034$ & $0.0164\pm0.0003$ \\
GCNII (tuned) & $0.0375\pm0.0073$ & $0.0220\pm0.0007$ \\
\midrule
Best GNN of the panel & $0.041$ & $0.023$ \\
\ours{} & $0.0075\pm0.0001$ & $0.0137\pm0.0002$ \\
\bottomrule
\end{tabular}
\end{table}

The GPS seeds give $0.00884$, $0.00728$ and $0.01082$ on ECHO-energy. The selected configurations use learning rate
$10^{-3}$ and no dropout. Trained on all $157{,}222$ official training graphs and tested on the full test set, the best GNN of the panel reaches $0.032$ on ECHO-energy. The $262$ runs took $15.2$ GPU hours on NVIDIA B200 GPUs.

\subsection{Training cost}
\label{app:traincost}
We report the cost of each method from the runs behind \Cref{tab:native} on the two ECHO tasks, with the GPU runs on NVIDIA B200, in
\Cref{tab:traincost}. \ours{} trains about $105$ million parameters with one fixed schedule and no architecture search, in
$4.8$ GPU hours per seed on ECHO-energy and $2.2$ on ECHO-diameter, and needs about $53$ milliseconds per test graph on one NVIDIA B200 GPU. The
tuned GPS trains $5.3$ and $0.85$ million parameters in $10$ and $6$ minutes for the selected configuration, needs $0.10$ and $0.14$ milliseconds per test graph on one NVIDIA RTX PRO 6000 GPU, and its selection over $131$ runs per
task takes $8.4$ and $6.8$ GPU hours. Kernel ridge regression fits in $7$ and $2$ minutes on $16$ CPU cores. The cost of
\ours{} therefore lies in one training run of a pretrained model, and the cost of the tuned GNN in its selection. In return, \ours{} reaches a test MAE $2.8$ times lower than kernel ridge regression on ECHO-energy, and on ECHO-diameter every seed of \ours{} is below every seed of the tuned GPS, as \Cref{app:tuned} shows. With adapters on the vision
encoder alone, as in \Cref{tab:lora}, \ours{} trains $17.7$ million parameters and reaches a test MAE of $0.0084$ on ECHO-energy,
below the $0.0090$ of the tuned GPS.
\begin{table}[h]
\centering
\caption{Cost of each method on the ECHO tasks of \Cref{tab:native}, from the runs behind that table, with the training runs and the inference of \ours{} on NVIDIA B200 GPUs and the inference of the tuned GPS on one NVIDIA RTX PRO 6000 GPU.}
\label{tab:traincost}
\small
\setlength{\tabcolsep}{4pt}
\begin{tabular}{llccc}
\toprule
Method & Task & Parameters & Training & Selection \\
\midrule
Kernel ridge & ECHO-energy & $12{,}000$ dual coefficients & $7$ min, $16$ CPU cores & five-fold cross-validation \\
 & ECHO-diameter & $5{,}760$ dual coefficients & $2$ min, $16$ CPU cores & five-fold cross-validation \\
\midrule
Tuned GPS & ECHO-energy & $5.3$M & $10$ min, selected configuration & $131$ runs, $8.4$ GPU hours \\
 & ECHO-diameter & $0.85$M & $6$ min, selected configuration & $131$ runs, $6.8$ GPU hours \\
\midrule
\ours{} & ECHO-energy & $105$M & $4.8$ GPU hours per seed & one fixed schedule \\
 & ECHO-diameter & $105$M & $2.2$ GPU hours per seed & one fixed schedule \\
\bottomrule
\end{tabular}
\end{table}

\textbf{Training time and memory of the tuned GNNs.} \Cref{tab:traincostgnn} reports, on ECHO-energy, the five GNNs tuned on validation in \Cref{tab:tuned} and \ours{}, with the training time of each run on one NVIDIA B200 GPU. The peak memory of \ours{} is measured on ECHO-energy with the recipe of \Cref{app:setup} on one NVIDIA RTX 6000 Ada GPU. On ECHO-diameter, the GNNs train in $1.7$ to $5.7$ minutes with a peak memory of $0.71$~GB or less, and \ours{} in $2.2$ hours. The GNNs reach these errors after the $262$ tuning runs of \Cref{app:tuned} on the two ECHO tasks, $15.2$ GPU hours in all, whereas \ours{} follows one fixed schedule without validation data.

\textbf{Scale of the ECHO errors.} The errors on the ECHO tasks are small because their targets vary on a small scale. The ECHO-diameter targets are the graph diameters divided by $40$, the scale at which the ECHO benchmark provides them, and the ECHO-energy targets keep their original scale. Predicting the mean of the training targets gives an MAE of $0.083$ on ECHO-energy and $0.150$ on ECHO-diameter, as \Cref{tab:simple} shows. We therefore read each error as the share of the error of this mean predictor that a method removes, in \Cref{tab:traincostgnn,tab:echoscale}. On this scale, \ours{} removes $91.0\%$ and $90.9\%$ of the error on ECHO-energy and ECHO-diameter, and matches the tuned GPS, which removes $89.2\%$ and $90.1\%$. The best GNN of the panel removes $50.6\%$ of the error on ECHO-energy. Kernel ridge regression on the pixels of the rendered images removes $69.9\%$ and $59.3\%$ and leaves $30.1\%$ and $40.7\%$ of the error, more than three and four times the $9.0\%$ and $9.1\%$ that \ours{} leaves.
\begin{table}[h]
\centering
\caption{Cost and error on ECHO-energy of the GNNs tuned on validation (\Cref{tab:tuned}) and of \ours{}: trained parameters, training time of one run, peak GPU memory, test MAE, and the share of the error of the mean predictor that each method removes.}
\label{tab:traincostgnn}
\small
\setlength{\tabcolsep}{4pt}
\begin{tabular}{lccccc}
\toprule
Method & Trained parameters & Training time & Peak GPU memory & Test MAE $\downarrow$ & Error removed $\uparrow$ \\
\midrule
GPS & $5{,}348{,}617$ & $10.4$ min & $1.83$ GB & $0.0090$ & $89.2\%$ \\
A-DGN & $109{,}441$ & $3.7$ min & $0.17$ GB & $0.0167$ & $79.9\%$ \\
GatedGCN & $2{,}707{,}713$ & $3.9$ min & $0.83$ GB & $0.0210$ & $74.7\%$ \\
GIN & $351{,}883$ & $3.0$ min & $0.28$ GB & $0.0254$ & $69.4\%$ \\
GCNII & $467{,}201$ & $2.7$ min & $0.26$ GB & $0.0375$ & $54.8\%$ \\
\midrule
\ours{} & $104{,}999{,}937$ & $4.8$ h & $36.3$ GB & $0.0075$ & $91.0\%$ \\
\bottomrule
\end{tabular}
\end{table}

\begin{table}[h]
\centering
\caption{Test MAE on the ECHO tasks and the share of the error of the mean predictor that each method removes.}
\label{tab:echoscale}
\small
\setlength{\tabcolsep}{4pt}
\begin{tabular}{lcccc}
\toprule
 & \multicolumn{2}{c}{ECHO-energy} & \multicolumn{2}{c}{ECHO-diameter} \\
\cmidrule(lr){2-3}\cmidrule(lr){4-5}
Method & MAE $\downarrow$ & Error removed $\uparrow$ & MAE $\downarrow$ & Error removed $\uparrow$ \\
\midrule
Best GNN of the panel (\Cref{tab:native}) & 0.041 & $50.6\%$ & 0.023 & $84.7\%$ \\
GPS tuned on validation (\Cref{tab:native}) & 0.0090 & $89.2\%$ & 0.0148 & $90.1\%$ \\
Kernel ridge on the pixels (\Cref{tab:simple}) & 0.025 & $69.9\%$ & 0.061 & $59.3\%$ \\
\midrule
\ours{} & 0.0075 & $91.0\%$ & 0.0137 & $90.9\%$ \\
\bottomrule
\end{tabular}
\end{table}

\subsection{Ablation without the VLM: learners on image statistics}
\label{app:simple}
To measure what the VLM adds, we train kernel ridge regression (RBF kernel) on the training graphs of \ours{} and test it
on its test graphs, on each of the four benchmarks, with three feature sets. The first holds the eigenvalues, trace and Frobenius norm of
each covariance map $\Kmat_0,\dots,\Kmat_3$, computed by the renderer, the second the eigenvalues of $\mathbf A$ and $\Ahat$,
and the third the rendered image itself, in grayscale at $256\times64$ pixels. The regularization, the kernel width and a log transform of the
target are chosen by five-fold cross-validation on the training graphs, the test graphs are used once, and every target is
identical to the corresponding target of \ours{}. As Table~\ref{tab:simple} shows, \ours{} reaches a lower error than every
feature set on both ECHO tasks, almost three times lower on ECHO-energy, and kernel ridge on the map spectra matches it on
Peptides-struct ($0.274$ compared with $0.278$). On ECHO-energy, the map spectra improve more on the mean of the
training targets than the adjacency spectra, which indicates that the node features that enter the maps matter. The node features of
ECHO-diameter are two-dimensional, so every covariance map has rank at most two, and the adjacency spectra are the
informative feature set there. The kernel ridge row of Table~\ref{tab:native} uses, for each benchmark, the feature set
chosen by cross-validation on the training graphs: the adjacency spectra on ECHO-diameter and the map spectra elsewhere.
Adding the eigenvalues, trace and Frobenius norm of the symmetrized cross-depth maps $\Cmat_{0,1}$ and $\Cmat_{1,2}$ of \Cref{app:crossdepth} to the map spectra lowers the error of kernel ridge on all four benchmarks, as \Cref{prop:bank} indicates and \Cref{tab:simple} shows.

\begin{table}[h]
\centering
\caption{Ablation without the VLM: test error of kernel ridge regression on statistics of the rendering, compared with \ours{}, on the four benchmarks of Table~\ref{tab:native}. MAE ($\downarrow$) on ECHO and Peptides-struct, average precision ($\uparrow$) on Peptides-func. The best value per column is in \textbf{bold}.}
\label{tab:simple}
\small
\setlength{\tabcolsep}{4pt}
\begin{tabular}{lcccc}
\toprule
 & \multicolumn{2}{c}{ECHO} & \multicolumn{2}{c}{Peptides} \\
\cmidrule(lr){2-3}\cmidrule(lr){4-5}
Features & energy $\downarrow$ & diameter $\downarrow$ & struct $\downarrow$ & func $\uparrow$ \\
\midrule
Covariance-map spectra & 0.021 & 0.106 & 0.274 & 0.583 \\
Covariance-map and cross-depth spectra & 0.017 & 0.102 & \textbf{0.267} & \textbf{0.613} \\
Adjacency spectra & 0.067 & 0.0164 & 0.289 & 0.564 \\
Pixels of the rendered image & 0.025 & 0.061 & 0.370 & 0.487 \\
Mean of the training targets & 0.083 & 0.150 & 0.687 & 0.165 \\
\midrule
\ours{} & \textbf{0.0075} & \textbf{0.0137} & 0.278 & 0.466 \\
\bottomrule
\end{tabular}
\end{table}

\subsection{Training-set size}
\label{app:peptides}
We train \ours{} with the recipe of \Cref{tab:native} on random subsets of $300$, $1{,}000$ and $3{,}000$ graphs of the official
training set of each Peptides task and of ECHO-diameter (seed $0$) and test it on the official test set. The GNN panel of
\Cref{tab:native} is trained on the same subsets and tested on the same graphs, and \Cref{tab:peptides} reports its best
architecture on test. As \Cref{tab:peptides} shows, \ours{} improves at every training-set size, and on Peptides-struct and
ECHO-diameter it is below every GNN of the panel at each size.
\begin{table}[h]
\centering
\caption{Our runs of \ours{} by the number of training graphs, with the recipe of \Cref{tab:native}, and, on Peptides-struct and ECHO-diameter, the best GNN of the panel trained on the same graphs. The last column is the entry of that table ($10{,}873$ training graphs on Peptides and $5{,}760$ on ECHO-diameter).}
\label{tab:peptides}
\small
\setlength{\tabcolsep}{4pt}
\begin{tabular}{lcccc}
\toprule
Training graphs & $300$ & $1{,}000$ & $3{,}000$ & all \\
\midrule
Peptides-struct, MAE $\downarrow$, \ours{} & 0.331 & 0.304 & 0.288 & 0.278 \\
Peptides-struct, best GNN of the panel & 0.396 & 0.358 & 0.326 & 0.303 \\
Peptides-func, AP $\uparrow$, \ours{} & 0.334 & 0.362 & 0.449 & 0.466 \\
ECHO-diameter, MAE $\downarrow$, \ours{} & 0.0544 & 0.0280 & 0.0198 & 0.0137 \\
ECHO-diameter, best GNN of the panel & 0.0561 & 0.0371 & 0.0251 & 0.023 \\
\bottomrule
\end{tabular}
\end{table}

\subsection{Linear readouts of frozen features on the benchmarks}
\label{app:frozenbench}
We read out the four benchmarks of \Cref{tab:native} and MUTAG linearly from the frozen features of Qwen3-VL-8B, from the raw
pixels, and from the HOG, LBP, GLCM and Gabor descriptors of the same renderings, with the splits of \Cref{tab:native,tab:render}.
The features are the mean-pooled image-token states of one layer, as for the probe of \Cref{sec:measures}. The readout is ridge
regression on ECHO and Peptides-struct, one-vs-rest logistic regression on Peptides-func and logistic regression on MUTAG, with
the regularization selected by cross-validation on the training graphs. As \Cref{tab:frozenbench} shows, the frozen features
improve on the raw pixels at each layer on all five benchmarks, and on Peptides-struct, Peptides-func and MUTAG they also
improve on the four descriptors together at each layer. Fine-tuned, \ours{} reaches $3.3$ and $3.1$ times lower error than
the best of these readouts on the two ECHO tasks, as \Cref{tab:native} shows. A readout with one hidden layer of $512$ units on the
frozen features reaches $0.453$ and $0.404$ MAE on Peptides-struct and $0.503$ and $0.493$ AP on
Peptides-func at layers $18$ and $36$. With the vision encoder and the connector randomly initialized, as in \Cref{tab:probectrl}, the pretrained features improve on the random features at each layer on the four benchmarks of \Cref{tab:native}.
\begin{table}[h]
\centering
\caption{Our linear readouts of frozen Qwen3-VL-8B features, of the same model with a randomly initialized vision encoder and connector, of raw pixels, and of image descriptors on the four benchmarks of \Cref{tab:native} and MUTAG: test MAE ($\downarrow$) on ECHO and Peptides-struct, average precision ($\uparrow$) on Peptides-func and accuracy ($\uparrow$) on MUTAG.}
\label{tab:frozenbench}
\small
\setlength{\tabcolsep}{3pt}
\begin{tabular}{lccccc}
\toprule
 & \multicolumn{2}{c}{ECHO} & \multicolumn{2}{c}{Peptides} & \\
\cmidrule(lr){2-3}\cmidrule(lr){4-5}
Features & energy & diameter & struct & func & MUTAG \\
\midrule
Raw pixels & 0.038 & 0.064 & 0.426 & 0.418 & 0.82 \\
HOG, LBP, GLCM and Gabor descriptors & 0.028 & 0.043 & 0.363 & 0.455 & 0.84 \\
Frozen features, layer $0$ & 0.029 & 0.057 & 0.344 & 0.479 & 0.89 \\
Frozen features, layer $9$ & 0.025 & 0.046 & 0.332 & 0.520 & 0.89 \\
Frozen features, layer $18$ & 0.027 & 0.048 & 0.339 & 0.506 & 0.89 \\
Frozen features, layer $27$ & 0.029 & 0.054 & 0.352 & 0.475 & 0.86 \\
Frozen features, layer $36$ & 0.030 & 0.055 & 0.355 & 0.466 & 0.95 \\
\midrule
Random vision encoder, layer $0$ & 0.035 & 0.071 & 0.392 & 0.396 & 0.81 \\
Random vision encoder, layer $9$ & 0.033 & 0.062 & 0.384 & 0.405 & 0.81 \\
Random vision encoder, layer $18$ & 0.030 & 0.061 & 0.386 & 0.407 & 0.79 \\
Random vision encoder, layer $27$ & 0.032 & 0.065 & 0.396 & 0.409 & 0.88 \\
Random vision encoder, layer $36$ & 0.032 & 0.066 & 0.387 & 0.422 & 0.82 \\
\bottomrule
\end{tabular}
\end{table}

\subsection{Ablation of the rendering}
\label{app:render}
We render the same graphs in
four ways, the covariance map, a node--link drawing, an adjacency ``spy'' plot and a plot of the spectrum, and fine-tune \ours{} identically on each. Each task is turned into classification: ECHO-diameter,
ECHO-energy and the first Peptides-struct target are binned at training-set tertiles, and MUTAG keeps its binary label.
Qwen3-VL-8B is trained with adapters on all modules on every rendering ($800$ training and $300$ test graphs, and $57$ test
graphs for MUTAG). We show that after fine-tuning, the covariance map reaches $0.86$ on the long-range ECHO-energy task, compared with $0.42$
to $0.56$ for the other renderings, and $0.87$ to $0.91$ on the other three tasks, as Table~\ref{tab:render} shows. On these three tasks, the adjacency plot reaches $0.89$ to $0.93$. Under identical fine-tuning of the vision encoder, the
covariance map reaches $0.71$ on ECHO-energy, compared with $0.39$ for a reimplementation of the node--link recipe of GITA
\citep{gita2024}, and $0.84$ on the molecular graphs of MUTAG, as Table~\ref{tab:gitah2h} shows. In Table~\ref{tab:gitah2h}, both renderings are
fine-tuned for $10$ epochs, on $800$ training and $300$ test ECHO-energy graphs and on $131$ and $57$ MUTAG graphs. The
GITA layout is the Kamada--Kawai algorithm that Graphviz neato implements, with node IDs drawn for graphs of at most
$60$ nodes, and the majority row is the most frequent class of the test split.
The gap between the features and the answers holds on all three renderings. We render the $70$ query and $210$ training
graphs of the seven-way task as node--link drawings and adjacency plots and repeat the probe and the zero-shot answers of
Qwen3-VL-8B in one run, with the covariance maps of the same graphs. Over five layers, the probe reads the family at $0.97$ on the covariance maps, $0.93$ to $0.96$ on the node--link drawings and $0.99$ to $1.00$ on the adjacency plots, while the answers of the same run, with the short prompt naming each rendering and on other GPUs than the runs of \Cref{app:setup}, reach $0.46$, $0.40$ and $0.39$.
On the node--link drawings and adjacency plots, the answers name no relational family ($0$ of $20$), while the probe reads $19$ or
$20$ of them.

\begin{table}[h]
\centering
\caption{Accuracy of \ours{} with adapters on all modules on four renderings of the same graphs. The best value per row is in \textbf{bold} and the second best \underline{underlined}.}
\label{tab:render}
\small
\setlength{\tabcolsep}{4pt}
\begin{tabular}{lcccc}
\toprule
Task & Covariance map & Node--link & Adjacency plot & Spectrum \\
\midrule
ECHO-diameter & \underline{0.91} & 0.83 & \textbf{0.92} & 0.88 \\
ECHO-energy & \textbf{0.86} & 0.42 & \underline{0.56} & 0.47 \\
Peptides-struct & \underline{0.87} & 0.86 & \textbf{0.89} & 0.86 \\
MUTAG & \underline{0.89} & 0.88 & \textbf{0.93} & 0.88 \\
\bottomrule
\end{tabular}
\end{table}

\begin{table}[h]
\centering
\caption{Accuracy with the node--link rendering of GITA and with the covariance map, Qwen3-VL-8B with vision-encoder adapters. The best is in \textbf{bold}.}
\label{tab:gitah2h}
\small
\begin{tabular}{lcc}
\toprule
Rendering & ECHO-energy & MUTAG \\
\midrule
Majority class & 0.35 & 0.72 \\
GITA node--link (Kamada--Kawai layout, node IDs) & 0.39 & \textbf{0.88} \\
Spring node--link & 0.34 & 0.86 \\
Covariance map & \textbf{0.71} & 0.84 \\
\bottomrule
\end{tabular}
\end{table}

\section{Reproducibility}
\label{app:repro}
This section states where each detail needed to reproduce our experiments is given. Section~\ref{sec:render} defines
the rendering, and the rendering paragraph of Appendix~\ref{app:setup} gives its panels, resolution and color maps. The
tasks paragraph of the same appendix gives the graph generators and their parameters, and its zero-shot paragraph gives
the models, the decoding settings and the prompts. The pixel classifiers, the linear probes, the few-shot readouts
and the fine-tuning of \ours{} are specified there with their hyperparameters, splits and seeds. Appendix~\ref{app:tuned}
gives the search grids and the selection rule of the tuned GNNs, and the compute paragraph of
Appendix~\ref{app:setup} gives the hardware. The
graph benchmarks use their official splits \citep{echo2025,dwivedi2022lrgb}, and the ECHO-energy training and test graphs are drawn at random from them, as Appendix~\ref{app:setup} details.

\textbf{Assets and licenses.} Table~\ref{tab:licenses} lists the license or terms of every model and dataset we use,
as stated by the official model cards, repositories and dataset releases. Hosted models are used through the interfaces of
their providers under the terms of service of these providers.

\begin{table}[h]
\centering
\caption{License or terms of each model and dataset used in this work.}
\label{tab:licenses}
\small
\begin{tabular}{p{8.6cm}p{6.6cm}}
\toprule
Asset & License or terms \\
\midrule
Qwen3-VL, Qwen3.5, Qwen2-VL, Qwen2.5-VL-7B and -32B & Apache License 2.0 \\
Qwen2.5-VL-3B & Qwen Research License Agreement \\
Qwen2.5-VL-72B & Qwen License Agreement \\
Gemma-4 & Apache License 2.0 \\
Gemma-3 & Gemma Terms of Use \\
SmolVLM2, Idefics2, Idefics3, LLaVA-1.6 (Mistral) & Apache License 2.0 \\
LLaVA-1.5 & Llama 2 Community License Agreement \\
Llama-3.2-11B and -90B & Llama 3.2 Community License Agreement \\
Llama-4-Maverick & Llama 4 Community License Agreement \\
Nemotron-Nano-12B-VL, Nemotron-Nano-VL-8B & NVIDIA Open Model License Agreement (the latter also the Llama 3.1 Community License) \\
Nemotron-omni-30B & NVIDIA Open Model Agreement \\
InternVL3-8B & MIT License \\
Kimi-K3 & Kimi K3 License \\
GPT-4o, GPT-4o-mini, GPT-4.1, GPT-5.5, Mistral-Medium & Terms of service of the provider (hosted) \\
ResNet-18 (torchvision) & BSD 3-Clause License (library), no separate license stated for the weights \\
\midrule
ECHO \citep{echo2025} & MIT License (code), CC BY 4.0 (data) \\
Peptides-func and Peptides-struct \citep{dwivedi2022lrgb} & CC BY-NC 4.0 \\
CSL \citep{murphy2019relational} & MIT License (benchmarking repository) \\
TUDataset \citep{tudataset2020} & No license stated, used as distributed for research \\
\bottomrule
\end{tabular}
\end{table}

\end{document}